\documentclass[10pt,twocolumn,letterpaper]{article}
\def\FULL{1}\def\JHFINAL{1}
\usepackage[pagenumbers]{lbs}   %
\usepackage[T1]{fontenc}
\usepackage{tgtermes}
\usepackage{graphicx}
\usepackage{amsmath,amssymb}
\usepackage{booktabs}
\usepackage{array}
\usepackage{xcolor}
\usepackage{pifont}\newcommand{\cmark}{\ding{51}}\newcommand{\xmark}{\ding{55}}   %
\newcommand{\pmark}{\textcolor{black!45}{\ding{51}}}   %
\usepackage{colortbl}
\usepackage{adjustbox}   %
\usepackage{xspace}

\newcommand{\benchname}{LIBERO-Belt}
\newcommand{\pick}{\textsc{pick}\xspace}
\newcommand{\place}{\textsc{place}\xspace}
\newcommand{\pid}{\ensuremath{\pi_{\Delta}}\xspace}   %

\usepackage{tikz}
\usetikzlibrary{arrows.meta,positioning,calc,decorations.pathreplacing}   %
\newcommand{\rev}[1]{#1}
\definecolor{jhfix}{rgb}{0.78,0.22,0.18}
\newcommand{\jhfix}[1]{\ifdefined\JHFINAL#1\else\textcolor{jhfix}{#1}\fi}
\definecolor{fixrr}{rgb}{0.10,0.35,0.80}\definecolor{fixau}{rgb}{0.80,0.45,0.05}\definecolor{fixnm}{rgb}{0.05,0.55,0.25}\definecolor{fixfg}{rgb}{0.55,0.20,0.70}
\newcommand{\fixrr}[1]{\ifdefined\JHFINAL#1\else\textcolor{fixrr}{#1}\fi}
\newcommand{\fixau}[1]{\ifdefined\JHFINAL#1\else\textcolor{fixau}{#1}\fi}
\newcommand{\fixnm}[1]{\ifdefined\JHFINAL#1\else\textcolor{fixnm}{#1}\fi}
\newcommand{\fixfg}[1]{\ifdefined\JHFINAL#1\else\textcolor{fixfg}{#1}\fi}
\definecolor{fixhm}{rgb}{0.85,0.10,0.60}\newcommand{\fixhm}[1]{\ifdefined\JHFINAL#1\else\textcolor{fixhm}{#1}\fi}
\definecolor{fixax}{HTML}{7B1FA2}
\definecolor{cutax}{HTML}{E00000}
\def\NOVIDEOS{1}
\ifdefined\SUPPONLY\def\WITHAPPENDIX{1}\fi
\ifdefined\FULL\def\WITHAPPENDIX{1}\fi
\ifdefined\FULL\else\usepackage{xr-hyper}\fi

\definecolor{lbsblue}{rgb}{0.21,0.49,0.74}
\usepackage[breaklinks,colorlinks,allcolors=lbsblue]{hyperref}
\ifdefined\SUPPONLY\else\ifdefined\FULL\else\fi\fi

\def\confName{LBS}
\def\confYear{2027}

\title{\benchname{}: Benchmarking Vision-Language-Action Models\\
When the World Keeps Moving}
\author{Jinhyung Kim \quad Dowon Kim \quad Jung Min Lee \quad Gunhee Lee\\
Hyunmin Lee \quad Jisung Kim \quad Sihaeng Lee \quad Seung Hwan Kim\\[0.4em]
Physical Intelligence Lab, LG AI Research}

\begin{document}
\ifdefined\SUPPONLY\maketitlesupplementary\else\maketitle\fi

\ifdefined\SUPPONLY\else
\begin{abstract}
In real-world robot deployment, objects are often in motion and the same task repeats, so
a policy must act on targets that move. Existing tabletop benchmarks for vision-language-action models mostly run in worlds
that hold still. We present \benchname{}, a simulated benchmark that extends LIBERO along two time axes to measure where current
models stand.
Objects, or their goal container, ride a conveyor belt at controlled speeds, and
multi-instance scenes demand repeated cycles under an instruction that does not state the count. Every policy runs as
an asynchronous server and is charged its measured inference latency in simulated time.
The evaluation of six general-purpose models, two-frame variants, and two models built for moving
objects yields three findings. First, a second input frame is the largest single improvement we measure on two of the three models. Second, charged latency changes the ranking of the models. Third, no model generalizes far beyond its training range on either held-out axis. The public $\pi_{0.5}$, finetuned with two differenced-image channels and served on an optimized path, which we call \pid, has the highest mean over the ten evaluation settings, 13.7 points above the strongest VLA baseline, the two-frame $\pi_{0.5}$, with the largest margins on held-out speeds and unseen repetition depths. On a real conveyor belt, \pid has the most successes of the five deployed policies.
\end{abstract}

\section{Introduction}
\label{sec:intro}

\begin{table*}[t]
  \centering
  \footnotesize
  \setlength{\tabcolsep}{3pt}
  \caption{Comparison of the primary simulation benchmarks. Physics = objects move through simulated contact, not scripted motion. Grey
  check (\pmark{}) = partial match, with the restriction in parentheses. Details in Sec.~\ref{sec:related}.}
  \label{tab:bench}
  \newcolumntype{L}[1]{>{\raggedright\arraybackslash}p{#1}}
  \begin{tabular}{@{}L{2.8cm}L{2.85cm}L{2.55cm}L{2.0cm}L{2.2cm}L{2.35cm}@{}}   %
    \toprule
    Benchmark & Moving targets & Physics & Latency charged & Speed variation & Repetition \\
    \midrule
    \benchname{} (ours) & conveyor belt & \cmark & \cmark{} (+swept) & \cmark{} (+held out) & \cmark{} (+count-free) \\
    \midrule
    \rowcolor{black!5} ReflexBench~\cite{chen2026reflex} & belt, balls, socket & \xmark & \cmark & \xmark & \xmark \\
    DOMINO~\cite{fang2026domino} & objects on paths & \pmark{} & \xmark & \cmark{} (+held out) & \xmark \\
    \rowcolor{black!5} DOM~\cite{xie2026dynamicvla} & sliding objects & \cmark & \pmark{} (real time) & \cmark{} (+held out) & \pmark{} (multi-step) \\
    RoboMME~\cite{dai2026robomme} & one cube & \xmark & \xmark & \cmark{} & \pmark{} (instructed) \\
    \rowcolor{black!5} LIBERO-Dynamic~\cite{ren2026liberodynamic} & objects on carriers & \cmark & \cmark & \cmark & \xmark \\
    VLALagBench~\cite{wen2026vlalagbench} & objects on closed paths & \pmark{} & \cmark{} (+swept) & \pmark{} (untrained) & \xmark \\
    \bottomrule
  \end{tabular}
\end{table*}

Robots deployed on factory lines and in warehouses rarely face a still scene. Parts arrive on conveyors and leave on
them, and the cycle repeats item after item. A policy deployed there must act on targets that move. However, LIBERO-style tabletop evaluations of vision-language-action (VLA) models run in worlds that
hold still: nothing moves after the rollout begins unless
the robot moves it, and every task is performed once. A public model reaches
97.1\% average success on LIBERO~\cite{liu2023libero,kim2025oft}, which says less about
manipulation being solved than about two demands the benchmark leaves untested, motion and repetition.

\benchname{} extends the assets and tabletop setting of LIBERO along these two time axes.
Moving-object suites put pick-and-place on a conveyor belt at five controlled speeds, with held-out speeds on both sides of the trained band. In the \pick family the objects ride the belt, and in the \place family the deposit basket does. Repeated-manipulation suites build
multi-instance scenes that require repetitions of the same cycle, with deeper
counts and a mid-episode belt pause held out. The count is set by the number of baskets in
the scene while the instruction stays count-free, and every instance is scored separately.

A moving world changes what evaluation must charge for. The belt advances while an inference runs, so every policy runs as an asynchronous server and is charged a delay set by its measured latency in simulated time. Under this latency-charged protocol the ranking of
VLAs depends on the latency charged; a model that ranks third of six at the minimum charged delay drops to last at the
charged latency.

Three findings about the evaluated models follow. A second input frame, 80\,ms of history, improves two of the three models we retrain more than any other single change. 
The order of the models changes with the delay they are charged. 
Generalization past the training range is narrow. Belts just beyond the trained speeds, and scenes with one or two more instances than trained, remove a large part of the remaining success. This holds for the general-purpose models and for the two models built for moving objects. These findings lead to a
recipe of existing parts on the public $\pi_{0.5}$: two differenced-image channels (the
pixel difference between the current frame and an earlier one), a rank-64
low-rank finetune, two-step flow sampling, and a fast serving path. The result stays inside the
two-step latency bin (two 40\,ms control steps); we call the finetuned model \pid. At 69.9\,ms of
measured inference latency ($k{=}2$, 80\,ms of simulated delay) \pid reaches 97.5 and 94.3\% on the trained belts, 89.3 and 67.2 on
the held-out speeds, and 74.6 and 85.9 on repetition. Among VLAs, it is first in every one of the ten settings, and its mean over them lies 13.7 points above the strongest baseline, the two-frame $\pi_{0.5}$.

This paper contributes:
\begin{itemize}
  \item \textbf{A benchmark for moving-object and repeated manipulation}
  (Sec.~\ref{sec:benchmark}) with belt speed as a difficulty control, scene-defined count-free
  repetition, per-instance scoring, and held-out speeds, depths, and a belt pause.
  \item \textbf{A latency-charged protocol and a study of public and purpose-built models}
  (Secs.~\ref{sec:benchmarking}--\ref{sec:speedgen}): six general-purpose VLAs, two-frame variants of three, and two
  purpose-built models, each served at its own measured latency.
  \item \textbf{A finetuning recipe that makes a general-purpose VLA the strongest VLA on moving scenes} (Sec.~\ref{sec:recipe}; Secs.~\ref{sec:mainresult}--\ref{sec:ablations}): the public $\pi_{0.5}$ with two differenced-image channels, a low-rank finetune and a fast serving path, leads every public and purpose-built VLA on all ten simulated settings and on a real conveyor belt (Sec.~\ref{sec:realrobot}).
\end{itemize}

\section{Related Work}
\label{sec:related}
\begin{figure*}[t]
  \centering
  \includegraphics[width=0.9\textwidth]{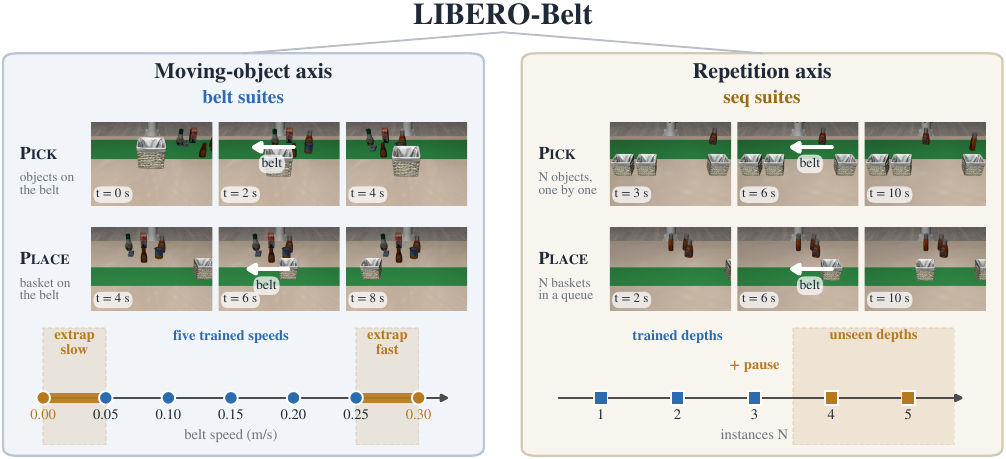}
  \caption{The \benchname{} benchmark. Left, the moving-object axis, where in \pick the objects ride the
  belt and in \place the deposit basket does, at five trained speeds and held-out speeds on
  both sides. Right, the repetition axis, with $N$ objects or $N$ baskets, depths 1--3
  trained and 4--5 unseen, and the pause variant. Frames are simulator
  renders at the times shown.}
  \label{fig:scenes}
\end{figure*}

\paragraph{Static benchmarks.}
The simulated benchmarks on which VLA policies are commonly evaluated contain no independently moving targets~\cite{liu2023libero,james2020rlbench,mees2022calvin,nasiriany2024robocasa,li2024simpler}. LIBERO-Plus~\cite{fei2025liberoplus} and LIBERO-PRO~\cite{zhou2025liberopro} are perturbation variants of LIBERO. They change camera pose, lighting, distractors, objects, initial states, or language before the rollout, but introduce no moving targets either.
\benchname{} adds continuous scene motion to its pick-and-place tasks.

\paragraph{Dynamic and repeated manipulation.}
Dynamic Object Manipulation (DOM), the benchmark of DynamicVLA~\cite{xie2026dynamicvla}, covers simulated and real
free-moving objects. DOMINO contributes scripted dynamic tasks across several embodiments,
with latency measured on its own hardware but not charged~\cite{fang2026domino}. MoveBench isolates motion
for a training-free corrector~\cite{zhang2026movebench}, and the concurrent ReflexBench pairs
reaction-critical tasks, one on a conveyor belt, with injectable inference
latency~\cite{chen2026reflex}. LIBERO-Industry puts LIBERO tasks on conveyors~\cite{sung2026liberoindustry}, DynaBench moves RLBench objects between sampled poses~\cite{vonhartz2026onehand}, and LIBERO-MAX changes the scene once mid-episode~\cite{zhang2026liberomax}. On repetition, RoboMME's counted-pick tasks leave vanilla VLAs
with low success~\cite{dai2026robomme} and CycleManip studies cyclic tasks with the count
given in language~\cite{wei2025cyclemanip}. Two concurrent benchmarks charge inference delay. LIBERO-Dynamic carries the LIBERO targets on moving trays, through contact friction, at several speed tiers and charges each model's calibrated latency in control steps~\cite{ren2026liberodynamic}. VLALagBench injects a latency sweep into moving-target tasks~\cite{wen2026vlalagbench}. Both carry their targets on moving trays or carriers and score single placements. \benchname{} evaluates what a deployed robot meets at a belt. Objects arrive and leave through contact physics, at a speed we vary and hold out. Placements repeat under an instruction that never states the count. Every policy is charged its measured latency under one harness. The recipe is then checked on a physical belt. Table~\ref{tab:bench} compares the related benchmarks with \benchname{}.

\paragraph{Latency-aware execution.}
Real-time chunking constrains each new chunk to agree with the actions executed while 
computed~\cite{black2025rtc}. VLASH and SmolVLA
build asynchronous inference in their serving stacks~\cite{tang2025vlash,shukor2025smolvla},
and real-time reinforcement learning formalizes acting while
thinking~\cite{ramstedt2019realtime}. A concurrent study tunes the chunk horizons and inference mode of $\pi_{0.5}$ for moving objects~\cite{li2026reactivevla}. These works build execution mechanisms for particular policies. We make the delay a benchmark condition: every policy is charged its measured latency in simulated time under one rule, the delay is swept as an axis, and the charge changes the ranking of public VLAs (Sec.~\ref{sec:success-latency}).

\paragraph{History inputs and shortcut learning.}
Conditioning an imitation policy on observation history invites causal shortcuts, the policy
copying its own past instead of reading the scene~\cite{dehaan2019causal,wen2020copycat}.
At VLA scale the injection point~\cite{li2024robovlms}, proprioception as a shortcut
channel~\cite{zhao2025proprio}, and visual trace prompts~\cite{zheng2024tracevla} have each
been studied. ForeTime-VLA distills a world-action-model teacher into $\pi_{0.5}$ for conveyor grasping~\cite{ma2026foretimevla}, and DiffWAM predicts latent frame differences as an auxiliary target~\cite{zhang2026diffwam}. Under scene motion, we measure which history encodings improve performance: a raw recent frame helps, and
making the motion explicit as an input on top of it helps more.

\section{The \benchname{} Benchmark}
\label{sec:benchmark}

\benchname{} extends LIBERO's object assets and Franka tabletop setting with a conveyor
belt controlled at 25\,Hz (Fig.~\ref{fig:scenes}). It contributes twelve training suites
along two time axes, ten moving-object suites and two repeated-manipulation suites, plus
evaluation-only suites for speed and count generalization. The suites partition the data and
the evaluation by belt speed and family; every model is trained on all twelve at once.

\subsection{Moving-object suites}
\label{sec:suites-moving}

Ten fixed-speed suites cover belt speeds 0.05--0.25\,m/s in 0.05\,m/s steps, six tasks each. In the \pick family all objects ride the belt, and the commanded one must be grasped and placed into a static basket. In the \place family the object sits still and a small basket rides the belt, so the policy must time the release into a moving basket. Each episode draws
the moving entity's belt offset from a per-speed window that keeps the time before the
target drifts out of reach roughly comparable across speeds.
Six layout permutations diversify training, and every evaluation cycles through all six,
ten episodes per layout. Two evaluation-only suites, extrap-slow and extrap-fast, draw random belt speeds
from outside the training band (0 to 0.05 and 0.25 to 0.30\,m/s).

The conveyor transports objects through simulated contact friction. Belt segments are
prismatic-joint bodies driven by a velocity actuator, objects move only through MuJoCo
contact friction, and the arm's reaction forces can push, tip, or back-drive the belt.
DOMINO's targets, by contrast, are kinematic bodies whose scripted motion stops on contact.
The demonstration oracle never edits simulation parameters per state, so training data and
evaluation share one physical world.
The training set holds 4{,}320 oracle demonstrations, 1{,}005{,}792 control steps over the twelve
suites.

\subsection{Repeated-manipulation suites}
\label{sec:suites-seq}

The repeated-manipulation (seq) suites present distractor-free scenes that contain exactly $N$ instances of the
commanded object and $N$ baskets. The required count $N \in \{1, 2, 3\}$ is therefore set by the scene alone. The instruction stays fixed and count-free (``Pick the objects on the belt and place them in separate baskets'' for \pick; ``Place the objects in separate baskets'' for \place). Each episode draws its belt speed uniformly from 0.05--0.15\,m/s, and
successive instances arrive one at a time, so the policy must read how many remain from the
scene itself. A separate evaluation suite, seq-eval, adds two held-out conditions:
unseen counts (depths $N = 4, 5$) and a belt pause of 0.8 to 2.4\,s fired by a proximity trigger near
the second instance.

\subsection{Metrics}
\label{sec:metrics}

Scoring reads simulator object poses only. A moving-object episode succeeds once its
commanded placement is geometrically satisfied. The success remains recorded for the rest of the episode. A
repeated-manipulation instance counts as placed only after it stays inside a basket's
containment envelope for 20 consecutive frames (0.8\,s). Episode-level success rate (SR)
then requires a maximum one-to-one object-to-basket matching to place all $N$ instances.

\subsection{Latency-charged evaluation protocol}
\label{sec:protocol}

Evaluation runs as an asynchronous client--server loop. The policy loads once behind a
server. The client owns the simulator and steps it once per control period $\tau = 40$\,ms (25\,Hz). It keeps executing the most recent action chunk while the next one is computed, so the world moves during inference as it would around a real robot.

Latency is charged in simulated time. Before evaluation, we measure each model's wall-clock inference latency on one reference accelerator over full evaluation runs and take the median of per-suite mean latencies $\ell$. The delay index $k = \max(1, \lceil \ell / \tau \rceil)$ is that latency rounded up to whole control steps. A chunk requested from the observation at step $s$ is installed
before step $s{+}k{+}1$, and the previous chunk covers the gap. The first new action therefore
starts $k\tau$ after its observation, never before $\ell$ has
elapsed. $k{=}1$ is the limit for a model faster than one control step, and the delay
schedule is independent of the evaluation hardware. Latencies that straddle a bin edge
differ by one step, by the same rule for every model. The executed actions of an $H$-action chunk are $k$ to $2k{-}1$ steps older than their observation, so a chunk runs out when $2k > H$ and the client holds its last action. We report that held fraction (hold-last) in the delay sweeps.
The protocol replays a constant per-model delay rather than per-call jitter, and the first
inference of an episode is uncharged, an optimistic warm start shared by every model.

\section{Public VLAs and a Reactive Recipe}
\label{sec:models}

\begin{table*}
  \centering
  \caption{Models on \benchname{} (SR \%), each at its own measured latency
  (delay index $k$). Belt = five-speed means; Extrap = random speeds beyond the slowest and the fastest trained speed;
  Seq = repetition depths 1--3; Unseen depth = 4--5 instances; Pause = a belt stop near the second instance at
  depth 3. The blocks are the native inputs, the same models with a second frame ($\Delta$ = gain), models
  built for moving objects, and $\pi_{\Delta}$ with and without RTC~\cite{black2025rtc} at serve time. Best score per column in bold; SR is compared
  within a task axis only. Shaded columns are conditions held out from training. $^{\dagger}$OpenVLA-OFT decodes the held-out speeds with the training suite's normalization statistics; the fixed-speed suites use their own.
  $^{\S}$PUMA finetuned without the future-prediction objective of its released recipe. $^{\ddagger}$the chunk runs out at the deployment delay ($2k > H$).}
  \label{tab:main}
  \scriptsize
  \setlength{\tabcolsep}{3pt}
  \begin{tabular}{llr rr >{\columncolor{black!7}}r>{\columncolor{black!7}}r rr >{\columncolor{black!7}}r>{\columncolor{black!7}}r >{\columncolor{black!7}}r>{\columncolor{black!7}}r}
    \toprule
    & & & \multicolumn{2}{c}{Belt} & \multicolumn{2}{c}{Extrap} & \multicolumn{2}{c}{Seq} & \multicolumn{2}{c}{Unseen depth} & \multicolumn{2}{c}{Pause} \\
    \cmidrule(lr){4-5} \cmidrule(lr){6-7} \cmidrule(lr){8-9} \cmidrule(lr){10-11} \cmidrule(lr){12-13}
    Model & Input & $k$ & \pick & \place & \pick & \place & \pick & \place & \pick & \place & \pick & \place \\
    \midrule
    OpenVLA-OFT & 1 frame & 5\rlap{$^{\ddagger}$} & 47.7 & 54.9 & 5.3\rlap{$^{\dagger}$} & 3.7\rlap{$^{\dagger}$} & 36.9 & 34.2 & 4.4 & 1.7 & 5.8 & 14.2 \\
    $\pi_{0.5}$ & 1 frame & 3 & 46.3 & 46.2 & 35.3 & 16.0 & 39.5 & 46.8 & 10.3 & 12.4 & 12.1 & 25.4 \\
    GR00T N1.6 & 1 frame & 6 & 22.6 & 34.1 & 9.9 & 11.0 & 22.2 & 44.4 & 1.5 & 4.3 & 0.4 & 7.5 \\
    GR00T N1.7 & 1 frame & 7 & 20.2 & 29.5 & 9.7 & 11.8 & 13.7 & 44.5 & 1.0 & 1.1 & 0.8 & 7.9 \\
    RLDX & 4-frame clip & 7 & 19.2 & 34.8 & 12.6 & 9.0 & 10.7 & 25.3 & 0.0 & 0.3 & 0.4 & 11.2 \\
    VLANeXt & 1 frame + state window & 9\rlap{$^{\ddagger}$} & 2.7 & 1.2 & 3.7 & 0.8 & 0.1 & 0.3 & 0.0 & 0.0 & 0.0 & 0.0 \\
    \midrule
    GR00T N1.6 & 2 frames & 7 & 50.5 & 68.8 & 28.6 & 33.5 & 18.8 & 62.8 & 1.5 & 1.7 & 0.0 & 8.8 \\
    & \textcolor{black!55}{$\Delta$} & & \textcolor{black!55}{$+27.9$} & \textcolor{black!55}{$+34.7$} & \textcolor{black!55}{$+18.7$} & \textcolor{black!55}{$+22.5$} & \textcolor{black!55}{$-3.5$} & \textcolor{black!55}{$+18.4$} & \textcolor{black!55}{$+0.1$} & \textcolor{black!55}{$-2.6$} & \textcolor{black!55}{$-0.4$} & \textcolor{black!55}{$+1.2$} \\
    OpenVLA-OFT & 2 frames & 6\rlap{$^{\ddagger}$} & 23.2 & 56.4 & 4.0\rlap{$^{\dagger}$} & 22.9\rlap{$^{\dagger}$} & 24.2 & 23.7 & 0.7 & 1.1 & 0.8 & 9.2 \\
    & \textcolor{black!55}{$\Delta$} & & \textcolor{black!55}{$-24.5$} & \textcolor{black!55}{$+1.5$} & \textcolor{black!55}{$-1.2$} & \textcolor{black!55}{$+19.2$} & \textcolor{black!55}{$-12.8$} & \textcolor{black!55}{$-10.5$} & \textcolor{black!55}{$-3.7$} & \textcolor{black!55}{$-0.6$} & \textcolor{black!55}{$-5.0$} & \textcolor{black!55}{$-5.0$} \\
    $\pi_{0.5}$ & 2 frames & 3 & 92.1 & 91.7 & 67.0 & 46.0 & 66.2 & 77.8 & 34.5 & 34.2 & 37.9 & 46.2 \\
    & \textcolor{black!55}{$\Delta$} & & \textcolor{black!55}{$+45.8$} & \textcolor{black!55}{$+45.5$} & \textcolor{black!55}{$+31.7$} & \textcolor{black!55}{$+30.1$} & \textcolor{black!55}{$+26.7$} & \textcolor{black!55}{$+31.0$} & \textcolor{black!55}{$+24.2$} & \textcolor{black!55}{$+21.8$} & \textcolor{black!55}{$+25.8$} & \textcolor{black!55}{$+20.8$} \\
    \midrule
    DynamicVLA & 2 frames & 3 & 94.2 & 92.2 & 62.0 & 46.0 & 70.6 & 84.7 & 39.2 & 11.9 & 22.5 & 32.1 \\
    PUMA$^{\S}$ & 5-frame flow & 5\rlap{$^{\ddagger}$} & 72.3 & 85.5 & 48.6 & 62.6 & 47.7 & 65.9 & 8.2 & 1.8 & 13.3 & 15.0 \\
    \midrule
    $\pi_{\Delta}$ (ours) & 3 frames as $\Delta I_{2,8}$ & 2 & 97.5 & 94.3 & 89.3 & 67.2 & 74.6 & \textbf{85.9} & \textbf{57.8} & 64.5 & \textbf{52.5} & 47.5 \\
    \quad + RTC & same inputs & 2 & \textbf{98.0} & \textbf{94.9} & \textbf{89.6} & \textbf{71.8} & \textbf{76.1} & 85.3 & \textbf{57.8} & \textbf{66.1} & 50.8 & \textbf{49.2} \\
    \bottomrule
  \end{tabular}
\end{table*}

\subsection{General-purpose and purpose-built VLAs}
\label{sec:sixmodel}

We finetune six general-purpose VLAs jointly on the twelve training suites, one checkpoint per model
with its released recipe (deviations in App.~\ref{app:recipe}), and evaluate them under
the protocol of Sec.~\ref{sec:protocol}: GR00T N1.6 and N1.7~\cite{gr00tn1_2025},
$\pi_{0.5}$~\cite{black2025pi05}, RLDX~\cite{rldx2026}, VLANeXt~\cite{wu2026vlanext}, and OpenVLA-OFT~\cite{kim2025oft}.
All but OpenVLA-OFT sample action noise, so their scores are the mean of two noise-seed runs.
We call these six native-input models (RLDX reads a four-frame clip, VLANeXt a proprioceptive window, the others a single frame).
Three of them, GR00T N1.6, OpenVLA-OFT and $\pi_{0.5}$, are also retrained with a second input frame, two control steps
(80\,ms) of history, other inputs unchanged.

Two models built for moving objects complete the set (Tab.~\ref{tab:main}, third block): DynamicVLA~\cite{xie2026dynamicvla} takes this
two-frame window in a 0.4B-parameter policy, and PUMA~\cite{fang2026domino} a four-frame history plus the current
frame, encoded as optical flow. Both are finetuned on our data (App.~\ref{app:recipe}).

\subsection{A reactive recipe for a general-purpose VLA}
\label{sec:recipe}

The recipe is a $\pi_{0.5}$ policy~\cite{black2025pi05} with two differenced-image channels as input, a low-rank finetune, and a serving path that keeps it inside the two-step latency bin. That bin holds the latencies that round up to two control steps ($40 < \ell \le 80$\,ms). We call the
finetuned model \pid\ (Fig.~\ref{fig:system}).

\paragraph{Inputs: two differenced-image channels.}
\label{sec:recipe-inputs}
A differenced image is the pixelwise difference between the current frame and the frame $g$ control steps earlier, $\Delta I_g = I_t - I_{t-g}$. It is halved and offset to mid-gray, so a still scene is uniform gray in an 8-bit image. Frame differencing is a standard motion
cue~\cite{wang2016tsn}, and App.~\ref{sec:deltaI} shows that explicit differencing improves performance
on top of the raw second frame. The channel enters the policy as one more image and costs one
image slot (1.6\,ms for $\Delta I_8$) plus a frame buffer.

The recipe feeds two of them, written $\Delta I_{2,8}$ in the tables (Fig.~\ref{fig:system}a). $\Delta I_2$ spans two
control steps (80\,ms) and is the reactive channel, reporting where the object moved since the
last chunk was requested. $\Delta I_8$ spans eight steps (320\,ms) and serves the slow held-out
belts, where the short window reads as a still scene. The two windows divide the held-out
axis (Sec.~\ref{sec:ablations}). $\pi_{0.5}$ reads three image slots, one of which is empty on LIBERO. The recipe
feeds the current base view, the current wrist view, $\Delta I_8$ in the empty slot, and $\Delta I_2$ in a fourth
slot added for it; augmentation keeps each difference image aligned with its
raw frame.

\paragraph{Training.}
\label{sec:recipe-train}
Low-rank adaptation (LoRA)~\cite{hu2022lora} adapters with rank 64 replace the full update of
the 2B PaliGemma language model~\cite{beyer2024paligemma}, whose base weights remain frozen. The
SigLIP image encoder~\cite{zhai2023siglip} and the 300M action expert are trained (Fig.~\ref{fig:system}b). As
in the released $\pi_{0.5}$ LIBERO configuration, the policy conditions on the image slots and
the prompt only, not on the robot state. The rank follows a rank sweep on the two-frame
variant (Tab.~\ref{tab:ladder}): rank 64
recovers most of the belt success a frozen backbone loses.
The optimizer and schedule follow the released $\pi_{0.5}$ LIBERO recipe; the 40k-step
budget and the halved batch of 128 are the deviations of App.~\ref{app:recipe}.

\paragraph{Sampling and serving.}
\label{sec:recipe-serve}
The client requests a ten-action chunk every $k$ control steps and installs it before step $s{+}k{+}1$ for an observation taken at step $s$. The previous chunk covers the gap, as in action chunking~\cite{zhao2023act} and asynchronous serving~\cite{black2025rtc,tang2025vlash,shukor2025smolvla}. The recipe only changes where
the policy lands on the latency axis.

\paragraph{Two-step flow sampling.}
The action expert of $\pi_{0.5}$ is a flow-matching head~\cite{lipman2023flow,black2024pi0}
that integrates a learned velocity field from noise to a ten-action chunk, in ten Euler
steps by default; we integrate it in two (Fig.~\ref{fig:system}c). Section~\ref{sec:ablations} measures what the
cut costs and shows that one step is not enough, so two is the floor for this sampler and
chunk length.

\paragraph{A fast serving path.}
The fast path removes the per-image transfers and conversions of the default serving
path and encodes same-shape image slots in one batched call, leaving the arithmetic unchanged
up to the order of floating-point reductions. Together with the two-step sampler it moves the
policy one delay bin earlier ($k{=}3$ to $k{=}2$); the latencies and the per-column effect are in Sec.~\ref{sec:ablations}. The fast path exists in the $\pi_{0.5}$ serving stack only (App.~\ref{app:repro}).

\paragraph{Real-time chunking on top of \pid.}
Real-time chunking (RTC)~\cite{black2025rtc} guides each new chunk to agree with the plan
already executing. On \pid (guidance weight $\beta{=}2$, the cap on the pull toward the previous plan at each denoising step, with the first two actions held) it stays in the $k{=}2$ bin. We call the unguided policy \pid and report RTC as a
serving row (Tab.~\ref{tab:main}).
\section{Experiments}
\label{sec:experiments}

\subsection{Public VLAs on \benchname{}}
\label{sec:benchmarking}
\label{sec:twoframe}

\begin{figure*}[t]
  \centering
  \includegraphics[width=0.84\textwidth]{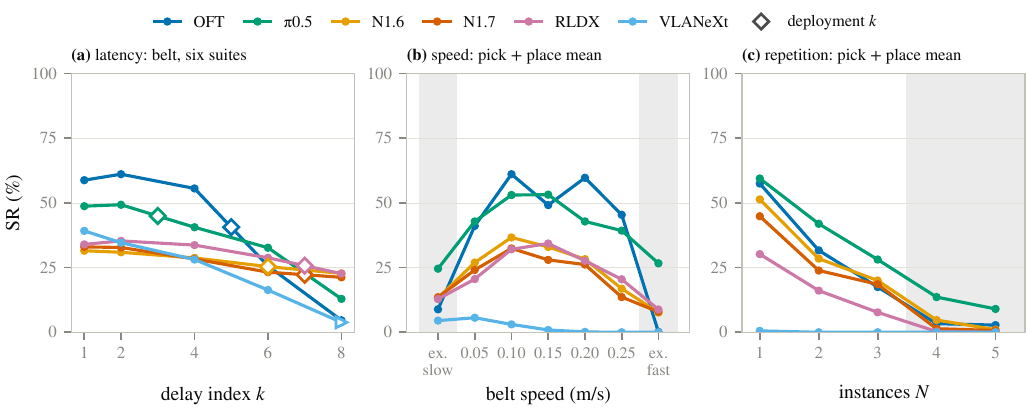}
  \caption{The six general-purpose models on the three axes; \pick and \place averaged in (b, c).
  (a) Belt success versus the delay index $k$; diamonds mark the
  deployment $k$ of Tab.~\ref{tab:main}, interpolated between sweep points where needed; VLANeXt's
  $k{=}9$ is drawn as a triangle at $k{=}8$. (b) Success versus belt speed, held-out ends shaded.
  (c) Success versus the number of instances $N$ on the seq-eval suite; $N = 4, 5$ are
  unseen. OpenVLA-OFT's
  held-out ends use the training suite's normalization statistics ($\dagger$ in Tab.~\ref{tab:main}).}
  \label{fig:ksweep}
\end{figure*}

Averaged over \pick and \place, OpenVLA-OFT leads the trained belts at 51.3\% and
$\pi_{0.5}$ follows at 46.2, with the third-placed model at 28.3. On the seq suites the order
flips: $\pi_{0.5}$ scores 43.2 against OpenVLA-OFT's 35.6.
Part of OpenVLA-OFT's belt lead is a protocol asymmetry. Its checkpoint selects normalization
statistics by suite, and using the 0.15\,m/s suite's statistics at every speed costs it
37.0 \pick points over the five trained speeds (Tab.~\ref{tab:oftnorm}).
Outside the trained
speed band, each of $\pi_{0.5}$, GR00T N1.6, GR00T N1.7 and RLDX loses at least 32\% of its score at the nearest trained speed at
the fast end and at least 37\% at the slow end. Beyond the trained depths (the shaded band of Fig.~\ref{fig:ksweep}c), every native-input model falls to 12.4 or
below, and under the pause none exceeds 12.1 on \pick or 25.4 on \place. None of the six generalizes far along either axis.

Four of the six consume a single timestep. The two with temporal input fare no
better: VLANeXt's 280\,ms window is proprioceptive, and RLDX's 240\,ms visual clip lands
below the single-timestep N1.6 (27.0 against 28.3 on the pooled trained belts). History in
the input is not sufficient by itself.

Training with the second frame improves GR00T N1.6 and $\pi_{0.5}$ more than any other single change we measure
(Tab.~\ref{tab:main}, second block). They gain 34.7 and 45.5
points of \place on the belt and 18.4 and 31.0 on seq, and 27.9 and 45.8 on belt \pick. OpenVLA-OFT pays one more control step of charged latency for the second frame, on the steep part of its latency curve (Fig.~\ref{fig:ksweep}a). It loses on belt \pick ($-24.5$) and on both seq columns, a drop consistent with the added latency.
With one frame, each model's \place curve peaks at the mid-band, consistent with a release timed for the average speed. The second frame removes the peak and recovers the slow end (N1.6 \place at 0.05\,m/s from 20.6\% to 80.1, Fig.~\ref{fig:onetwo}).

The two models built for moving objects do well on the trained belts but keep the same generalization gaps (Tab.~\ref{tab:main}, third block).
DynamicVLA, built around the same two-frame window, scores 94.2 on belt \pick and 92.2 on \place, 2.1 points above the two-frame $\pi_{0.5}$ on \pick and within half a point
on \place. PUMA reaches 72.3 and 85.5 on the belt. Neither
closes the generalization gap on the held-out settings. Outside the trained speed band, DynamicVLA loses 31 to 48
points against its trained-band mean, and its \pick success falls from 86.5 to 56.2\%
between one and three repetitions. PUMA keeps 48.6 and 62.6 on the held-out belts but 8.2
and 1.8 at the unseen depths.

\subsection{Latency changes the ranking}
\label{sec:success-latency}

Figure~\ref{fig:ksweep}a sweeps
$k \in \{1, 2, 4, 6, 8\}$ on six belt suites, \pick and \place at 0.05, 0.15,
and 0.25\,m/s.

The ranking is latency-conditional. At $k{=}8$, the order becomes GR00T N1.6, RLDX, GR00T
N1.7, $\pi_{0.5}$, OpenVLA-OFT, VLANeXt. OpenVLA-OFT drops 54.2 points from $k{=}1$ to $k{=}8$ and
$\pi_{0.5}$ 35.8, while the three slowest-declining models drop by 8.8 to 11.8. VLANeXt
is the sharpest case. It reaches 39.2\% at $k{=}1$, third of six, but its deployment delay
is $k{=}9$ and it scores 3.8 at $k{=}8$. Its low score in Tab.~\ref{tab:main}
is therefore strongly affected by charged latency. The penalty steepens with belt
speed: at $k{=}8$ the six-model mean keeps 62, 32 and 17\% of its $k{=}1$ score at 0.05, 0.15 and
0.25\,m/s (Tab.~\ref{tab:speedlat}). At $k{=}8$, relative retention decreases as belt speed increases. The order also follows the chunk length. OpenVLA-OFT, VLANeXt and $\pi_{0.5}$ serve chunks of 8, 8 and 10 actions and run out at $k{=}8$, while the GR00T models and RLDX serve chunks of 16 and never run out.

\subsection{Speed extrapolation}
\label{sec:speedgen}

\begin{figure*}[t]
  \centering
  \includegraphics[width=0.84\textwidth]{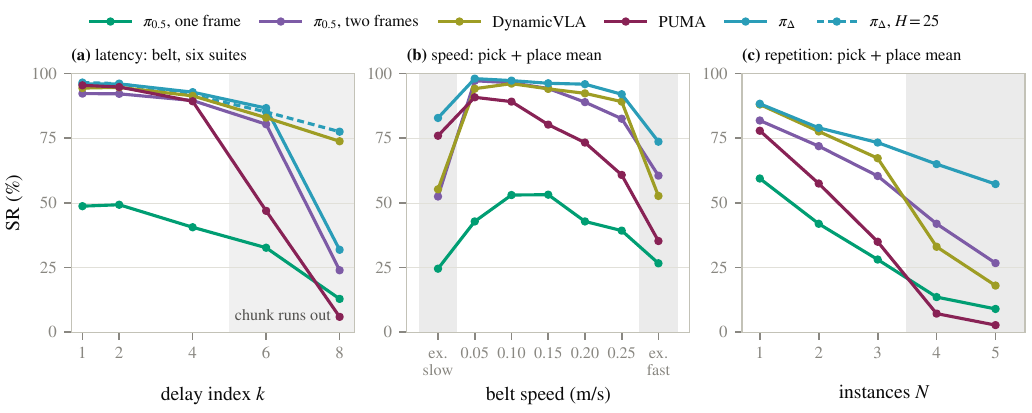}
  \caption{\pid against $\pi_{0.5}$ and the two purpose-built models on the three axes. (a) Belt success versus the delay
  index $k$ for $\pi_{0.5}$ and \pid (ten-action chunks; dashed:
  25 actions), DynamicVLA (20) and PUMA (8); shaded for $k > 5$, where a ten-action chunk runs out
  ($2k > H$). (b) Success versus belt
  speed, held-out ends shaded. (c) Success versus the number of instances $N$; $N = 4, 5$ are
  unseen.}
  \label{fig:recipe}
\end{figure*}

The Extrap columns of Tab.~\ref{tab:main} draw episode speeds from outside the
trained band on each side. Success drops sharply above the trained range (Fig.~\ref{fig:ksweep}b): pooling \pick
and \place, $\pi_{0.5}$ retains 68\% of its fastest-trained score, the GR00T models and RLDX
43 to 58\%, and OpenVLA-OFT none. The slow end
is gentler on \pick (51 to 69\% retained by $\pi_{0.5}$, the GR00T models, and RLDX) than on
\place (at most 52\%). Interpolation is not the difficulty: a diagnostic suite that draws each episode's speed
between the trained ones (Tab.~\ref{tab:persuite}) leaves five of the six models within 4.9 points of their trained-speed
means. OpenVLA-OFT loses there through the normalization statistics and is excluded
from speed-generalization claims. What the models lack is extrapolation past the trained band.

\begin{table*}
  \centering
  \caption{Ablations of $\pi_{\Delta}$ (SR \%; each row at its own measured
  latency $\ell$ and delay index $k$). (a) Input window: $\pi_{\Delta}$, the two-frame $\pi_{0.5}$, and the window-length sweep; aux = the point-track auxiliary head (training only). (b) Sampling steps and serving path of
  $\pi_{\Delta}$; 0.25\,m/s = the fastest trained belt; + RTC = real-time-chunking guidance;
  $^{\ast}$charged at the two-step fast-path $\ell$ (fixed $k{=}2$). Best per column in bold within each panel; shaded columns are conditions held out from training.}
  \label{tab:recipe}
  \scriptsize
  \setlength{\tabcolsep}{2pt}
  \begin{minipage}[t]{0.561\textwidth}\centering
  (a) Input window\\[2pt]
  \resizebox{\linewidth}{!}{%
  \begin{tabular}{lrr rr >{\columncolor{black!7}}r>{\columncolor{black!7}}r rr >{\columncolor{black!7}}r>{\columncolor{black!7}}r >{\columncolor{black!7}}r>{\columncolor{black!7}}r}
    \toprule
    & & & \multicolumn{2}{c}{Belt} & \multicolumn{2}{c}{Extrap} & \multicolumn{2}{c}{Seq} & \multicolumn{2}{c}{Unseen depth} & \multicolumn{2}{c}{Pause} \\
    \cmidrule(lr){4-5} \cmidrule(lr){6-7} \cmidrule(lr){8-9} \cmidrule(lr){10-11} \cmidrule(lr){12-13}
    Inputs & $\ell$ & $k$ & \pick & \place & \pick & \place & \pick & \place & \pick & \place & \pick & \place \\
    \midrule
    $\Delta I_{2,8}$ ($\pi_{\Delta}$) & 69.9 & 2 & 97.5 & 94.3 & 89.3 & \textbf{67.2} & 74.6 & \textbf{85.9} & 57.8 & \textbf{64.5} & \textbf{52.5} & 47.5 \\
    two-frame & 101.0 & 3 & 92.1 & 91.7 & 67.0 & 46.0 & 66.2 & 77.8 & 34.5 & 34.2 & 37.9 & 46.2 \\
    \midrule
    $\Delta I_{2}$ & 68.3 & 2 & 98.1 & \textbf{94.4} & 81.9 & 54.9 & 72.5 & 80.1 & 49.8 & 46.2 & 37.9 & \textbf{52.1} \\
    $\Delta I_{2,16}$ & 69.3 & 2 & \textbf{98.4} & 94.0 & \textbf{91.8} & 59.7 & 73.0 & 78.5 & 53.6 & 54.4 & 45.0 & 36.2 \\
    $\Delta I_{2,16}$ + aux & 69.0 & 2 & 98.0 & 93.5 & 88.8 & 63.5 & 72.4 & 81.1 & \textbf{58.9} & 48.0 & 50.0 & 38.8 \\
    $\Delta I_{2,8,16}$ + aux & 80.3 & 3 & 97.4 & 93.7 & 85.4 & 64.4 & \textbf{75.9} & 84.1 & 56.9 & 51.1 & 43.3 & 41.2 \\
    \bottomrule
  \end{tabular}}
  \end{minipage}\hfill
  \begin{minipage}[t]{0.405\textwidth}\centering
  (b) Sampling steps and serving path ($\pi_{\Delta}$)\\[2pt]
  \resizebox{\linewidth}{!}{%
    \begin{tabular}{@{}lrr >{\columncolor{black!7}}r>{\columncolor{black!7}}r rr rr@{}}
    \toprule
    & & & \multicolumn{2}{c}{Extrap} & \multicolumn{2}{c}{0.25\,m/s} & \multicolumn{2}{c}{Seq} \\
    \cmidrule(lr){4-5} \cmidrule(lr){6-7} \cmidrule(lr){8-9}
    Steps, path & $\ell$ & $k$ & \pick & \place & \pick & \place & \pick & \place \\
    \midrule
    10, default & 106.9 & 3 & 83.3 & 64.2 & 88.6 & 88.3 & 73.7 & 81.4 \\
    2, default & 96.0 & 3 & 83.6 & 66.2 & 91.5 & 87.2 & 74.1 & 83.8 \\
    2, fast ($\pi_{\Delta}$) & 69.9 & 2 & 89.3 & 67.2 & 94.3 & 89.7 & 74.6 & \textbf{85.9} \\
    \midrule
    2, fast + RTC & 77.2 & 2 & \textbf{89.6} & \textbf{71.8} & \textbf{96.1} & \textbf{92.1} & \textbf{76.1} & 85.3 \\
    1, fast$^{\ast}$ & 69.9 & 2 & 87.1 & 67.2 & 89.9 & 88.5 & -- & -- \\
    \bottomrule
  \end{tabular}
}
  \end{minipage}
\end{table*}

\subsection{\pid against the public VLAs}
\label{sec:mainresult}

A changed finetuning recipe on a public model, not a new architecture, gives the strongest VLA in our evaluation.
\pid leads PUMA, DynamicVLA, and the two-frame $\pi_{0.5}$ on every column of Tab.~\ref{tab:main} and at every speed and depth of Figs.~\ref{fig:recipe}b and~\ref{fig:recipe}c. Its ten-column mean lies 13.7 points above the second-best VLA, the two-frame $\pi_{0.5}$. The margin over the best other model is 14.6 to 30.3 points on held-out speed \pick, the unseen depths and pause \pick, and 1.2 to 4.6 elsewhere. On the trained speeds and depths, the lead over the best existing model is at most
6 points. On the held-out conditions, it grows to 7 and 13 points at the slow and fast held-out speeds and to 23 and 31 at depths four
and five. Under the belt pause, \pid has higher means than every other model (52.5 \pick and 47.5 \place), although the
pause is the held-out condition on which it scores lowest. A simple recipe thus narrows the generalization gap of the base model. 
Separately, a per-instance failure analysis of \pid on the standard repetition suites (App.~\ref{app:failures}) shows that most unplaced instances were set down on the basket rim, dropped, or never lifted before they rode out of reach. Basket reuse was rare.
Beyond the VLAs, App.~\ref{app:wam} compares \pid with four world-model policies.

\subsection{Ablations}
\label{sec:ablations}

\paragraph{Window length.}
The rows of Tab.~\ref{tab:recipe}a sweep the window length of the second, longer difference
channel. All recipe variants use two sampling steps and the fast serving path, the two-frame reference ten steps and the
default path. \pid is the 8-step
window. With $\Delta I_2$ alone the recipe reaches 81.9 \pick and 54.9 \place on the
held-out belts. A 16-step window lifts both by $+9.9$ and $+4.8$, an 8-step window by $+7.4$ and $+12.3$. The window was chosen on these held-out suites; the choice does not affect the ranking, since every $\Delta I$ variant leads every model of Tab.~\ref{tab:main} on held-out speed \pick and both unseen depths. The 16-step window is the better \pick channel
at the fast belt (86.1 against 83.1) and the 8-step window the better \place channel at the
slow belt (70.1 against 55.1).

\paragraph{Sampling steps and serving path.}
Tab.~\ref{tab:recipe}b separates the effects of the sampling steps and the serving path. Cutting the
flow integration from ten steps to two moves the policy from 106.9 to 96.0\,ms, still inside
the $k{=}3$ bin, and changes the columns by at most 2.9 points. The fast serving path then cuts
the latency to 69.9\,ms ($k{=}2$) and gains on every column
over the two-step default-path row, by 5.7 \pick and 1.0 \place held out. Within the bin the
sampler still matters: one Euler step at the same charge costs 2.2 \pick held out and 4.4
\pick and 1.2 \place on the fastest trained belt, so we use two sampling steps.
Real-time chunking (+ RTC) gains mainly on held-out \place (71.8 against 67.2); the other columns of Tab.~\ref{tab:recipe}b move by at most 2.4 points.

\paragraph{What latency costs.}
Delay hurts in two ways (Fig.~\ref{fig:recipe}a; App.~\ref{app:latcost}). While $2k \le H$, success falls gently with the
age of the observation (\pid: 96.0 to 92.8 from $k{=}1$ to $4$ on the six belt suites). Once $2k > H$ the chunk runs
out before its successor arrives. A short hold costs little (86.7 at $k{=}6$, the last action held for 32\% of the steps), while a long hold collapses success (31.9 at $k{=}8$, held for 73\% of the steps). The same recipe emitting 25 actions keeps 77.5.
DynamicVLA's 20-action chunk never runs out on this grid and it keeps 73.8 at $k{=}8$. PUMA's 8-action chunk runs
out from $k{=}5$ and it falls to 6.0. The large high-delay gain is
largely explained by action supply rather than by training on longer chunks. To separate the two, we serve the same 25-action checkpoint but let the client keep only the first ten of the 25 predicted
actions. The run then behaves like a ten-action chunk, running out at $k{=}8$ as the ten-action recipe does, while the trained
policy stays the same. Relative to serving all 25
predictions, the cap changes success by $+1.0$ points at $k{=}4$ and by $-46.2$ at $k{=}8$ (36 task pairs, two seeds; bootstrap
95\% confidence interval (CI) over tasks $[-50.8, -41.5]$). Delay and update period can also be set separately (App.~\ref{app:latcost}). The client then executes
actions $d$ to $d{+}p{-}1$ of each chunk, whose mean age is $d + (p{-}1)/2$ steps. The two settings with the same mean age of 4.5 steps, $(d, p) = (2, 6)$ and $(4, 2)$, differ by 0.6 points (CI $[-0.8, +2.1]$). Success is therefore similar at the same mean age when the chunk does not run out.

\paragraph{What did not help.}
\label{sec:nothelp}
Two training changes were tried and left out. The first is a point-track auxiliary head inspired by Pri4R~\cite{kim2026pri4r} supervised by
simulator-ground-truth tracks on two input windows (the two lower rows of Tab.~\ref{tab:recipe}a), which trails the
8-step window on both held-out columns (App.~\ref{app:nothelp}). The second is a \pid variant retrained with a 25-action chunk,
whose high-delay advantage the capped comparison above traces to action supply rather than to training.

\subsection{Transfer of the differenced-image input}   %
\label{sec:transfer}

The difference channel was also tested on GR00T N1.6, where it adds $+15.3$ \pick and
$+11.4$ \place on the belt over a plain second frame and $+6.7$ on repeated \pick
(Tab.~\ref{tab:inputs}). It also scores higher on the belt at lower latency than optical flow
and a flow-derived belt velocity fed as state. On $\pi_{0.5}$, the matched comparison is Tab.~\ref{tab:ladder}, where at the same delay and sampler the channel lifts the
rank-64 variant on the belt.

\subsection{Real-robot study}
\label{sec:realrobot}
\begin{figure}[t]
  \centering
  \includegraphics[width=\columnwidth]{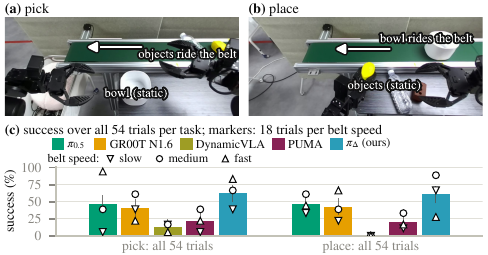}
  \caption{Real-robot study. (a, b) Head-camera views of the two tasks. (c) Success over all 54 trials per task and
  policy, 95\% Wilson intervals; the markers are the 18-trial successes at each belt speed.}
  \label{fig:realrobot_body}
\end{figure}
We deployed five policies on a ROBOTIS FFW-SG2~\cite{robotis2025aiworker} at a real conveyor belt
(Fig.~\ref{fig:realrobot_body}): the one-frame $\pi_{0.5}$, \pid, GR00T N1.6, DynamicVLA, and PUMA. Each is finetuned on the same 324 teleoperated demonstrations
and runs as an asynchronous server that pays its measured round-trip latency. On the robot, \pid keeps the released
ALOHA configuration (50-action chunks) with $\Delta I_2$ and $\Delta I_5$ at 15\,Hz.
In \pick, three objects ride the belt and the bowl is static; in \place the objects sit still and the bowl rides the belt.
Each task runs at three belt speeds, 18 trials per speed.

\pid has the highest success rate on both tasks, 34 and 33 of 54 trials (63 and 61\%), and the highest mean subgoal
progress, the fraction of three graded subgoals passed (0.69 and 0.83; App.~\ref{app:realrobot}). The five policies rank the
same way on both tasks and on progress: \pid, the one-frame $\pi_{0.5}$, GR00T N1.6, PUMA, DynamicVLA. The one-frame $\pi_{0.5}$ is second, but its successes depend on the belt speed (17 of 18 on the fast \pick belt against 1 of 18 on the slow one). The lowest per-speed count of \pid is 5 of 18. The pooled counts do not separate the two (Fisher $p = 0.12$ and $0.18$). On the fast belt the one-frame $\pi_{0.5}$ beats \pid, 17 against 15 on \pick and 8 against 5 on \place; \pid leads on the slow and medium belts. The two models built for moving objects, which lead every one-frame
model on the simulated belts, come last under our real-robot finetuning setup. PUMA succeeds in 12 and 11 trials, DynamicVLA in 7 and 0. On \place, DynamicVLA moved mainly its left arm in 50 of its 54 trials, against 18 for the one-frame $\pi_{0.5}$ and \pid. Its median time to move an end effector 5\,cm was 8.7 to 13.7\,s per belt speed, against 1.4 to 2.4\,s for the $\pi_{0.5}$ policies.  

\section{Conclusion and Limitations}
\label{sec:conclusion}

\benchname{} adds two time axes to a static tabletop benchmark, scene motion and
repetition, and charges every policy the latency it measures. Six general-purpose VLAs and two purpose-built models, each served at its own latency, support three conclusions. First, a second input frame is the single change that helps two of the three general-purpose VLAs most. Second, charging each model its measured latency changes the ranking by success rate. Third, every model loses much of its success a short way past its training range, on both
held-out axes. A proposed recipe, \pid, a public $\pi_{0.5}$ with changed inputs, finetuning and serving, leads every other VLA on all ten simulated settings and on a real conveyor belt, each at measured inference latency.

The benchmark is simulated and the latencies it charges are those of one reference
accelerator, so the protocol treats delay as a sweepable axis. 
The protocol charges inference latency alone; the sensing, transport and actuation delays of a deployment are outside the charge and move it further along the delay axis.
The recipe is tuned on one model family.
Closing the sim-to-real gap is a direction for future work.

\fi

\ifdefined\SUPPONLY\else
{\small
\bibliographystyle{ieeenat_fullname}
\bibliography{refs}
}
\fi

\ifdefined\WITHAPPENDIX
\ifdefined\FULL\clearpage\fi   %
\appendix
\makeatletter
\@addtoreset{table}{section}\@addtoreset{figure}{section}
\makeatother
\setcounter{table}{0}\setcounter{figure}{0}
\renewcommand{\thetable}{\thesection\arabic{table}}
\renewcommand{\thefigure}{\thesection\arabic{figure}}
\renewcommand{\theHtable}{app.\thesection.\arabic{table}}
\renewcommand{\theHfigure}{app.\thesection.\arabic{figure}}

\definecolor{fixsp}{HTML}{2E7D32}
\providecommand{\fixsp}[1]{\ifdefined\JHFINAL#1\else\textcolor{fixsp}{#1}\fi}
\definecolor{cutap}{HTML}{E00000}\definecolor{revap}{HTML}{00897B}
\makeatletter\providecommand{\ap@plain}{\def\fixau##1{##1}\def\fixsp##1{##1}\def\fixrr##1{##1}\def\fixfg##1{##1}\def\fixhm##1{##1}\def\fixnm##1{##1}\def\rev##1{##1}\def\jhfix##1{##1}}
\DeclareRobustCommand{\cutap}[1]{\ifdefined\JHFINAL\else\ifdefined\APCUTPREVIEW\else{\ap@plain\textcolor{cutap}{#1}}\fi\fi}
\DeclareRobustCommand{\revap}[1]{\ifdefined\JHFINAL#1\else{\ap@plain\textcolor{revap}{#1}}\fi}\makeatother
\section{Benchmark and Protocol Details}
\label{app:repro}

\paragraph{Mechanism.} The belt is a chain of prismatic-joint segment bodies tiled along the travel axis at a
${\sim}1.7$\,cm pitch. Each segment has its own MuJoCo velocity actuator under one shared speed command. A 2\,cm clearance across the travel axis separates the belt from the rebuilt table collision boxes.
Segments use MuJoCo's default contact solver parameters (solref and solimp unset), friction 1.0, and a contact filter
(contype 1, conaffinity 0) that lets them touch objects but not each other. The only geometry concession is the segment
thickness of 0.025\,m, raised from 2\,mm after fast-falling objects tunneled through the thinner plate in one 2\,ms step.

\paragraph{Actuator calibration and effective speed.} The actuator gain and joint damping ($k_v{=}1000$, $d{=}50$) are the only tuned physical parameters. They were chosen after the arm's reaction forces back-drove the belt at a lower gain, which shows
that the contact acts in both directions. The steady-state identity $v = k_v c/(k_v{+}d) = 0.952\,c$ puts each suite's effective belt
speed 4.8\% below its label (0.238\,m/s at 0.25\,m/s).

\paragraph{Parameter provenance.} Everything except the belt is inherited unchanged, with three scene-level
exceptions. Cameras render at 256 pixels rather than LIBERO's 128, and tasks declared on the floor layout are loaded into the
tabletop base scene so the belt has a table to sit on. The \place suites and all repeated-manipulation suites use LIBERO's
basket scaled by 0.7, which shrinks the scored region from $12.2 \times 12.2 \times 13.9$\,cm to
$8.6 \times 8.6 \times 9.7$\,cm and tightens the placement check. The moving-object \pick suites keep the stock basket. Objects carry the upstream LIBERO assets byte for byte (friction 0.95,
solref 0.001/1, density 100\,kg/m$^3$), and the table keeps LIBERO's 0.6 friction. The robot, gripper, controller and
solver options are stock robosuite. Control runs at 25\,Hz rather than upstream LIBERO's 20.

\paragraph{Fidelity caveats.} With an effective sliding $\mu$ of 1.0 object--belt and 2.0 object--gripper,
transport is effectively no-slip. The upstream assets are light (the milk carton's collision boxes
at 100\,kg/m$^3$ come to 31.7\,g). Segments recirculate by teleport. A segment that passes the end of the belt is moved back to the start
by a position reset that keeps its velocity, so the belt is continuous in contact but not in position. The contact-only motion of Sec.~\ref{sec:benchmark} holds for objects, not for segments.

\paragraph{Belt-pause condition.} In the pause tasks (repetition depth three), the pause arms once the end-effector comes within 0.35\,m (\pick) or 0.40\,m (\place) of the second target instance. Once armed it
fires with per-step probability 0.06, and deterministically once the
distance falls below half the arming radius. The belt stops for a uniformly drawn 0.8--2.4\,s (20--60
control steps) and then resumes at the episode's speed.

\paragraph{Training data.} Table~\ref{tab:data} lists the twelve training suites (11.18\,h of demonstrations at 25\,Hz). The scripted oracle keeps 92.0\% of its
attempts on the moving-object suites and 69.8\% on the seq suites. No part of the training suites is held out. The no-op filter of the RLDS
pipeline (OpenVLA-OFT, VLANeXt) removes no step, so every trainer sees the same frames.
\begin{table*}
  \centering
  \caption{The twelve training suites. A demonstration is one scripted-oracle episode whose success check passed by the end of the episode;
  attempts whose monitored target leaves the belt are discarded and re-drawn. Moving-object tasks hold 60 demonstrations (10 per layout
  permutation), seq tasks 20 at a belt speed drawn from 0.05--0.15\,m/s. Length in 25\,Hz control steps;
  yield = kept episodes over attempts; share = fraction of all training frames. Gray rows break a seq suite down by repetition depth.}
  \label{tab:data}
  \small
  \setlength{\tabcolsep}{4pt}
  \begin{adjustbox}{max width=0.94\textwidth}
  \begin{tabular}{@{}l c rr r rrrr r r@{}}
    \toprule
    Suite & Belt & Tasks & Demos & Frames & \multicolumn{4}{c}{Length} & Yield & Share \\
    \cmidrule(lr){6-9}
    & (m/s) & & & & mean & median & min--max & mean (s) & (\%) & (\%) \\
    \midrule
    \pick 0.05 & 0.05 & 6 & 360 & 65,680 & 182.4 & 181.0 & 159--251 & 7.3 & 99.2 & 6.5 \\
    \pick 0.10 & 0.10 & 6 & 360 & 66,928 & 185.9 & 183.0 & 157--250 & 7.4 & 99.2 & 6.7 \\
    \pick 0.15 & 0.15 & 6 & 360 & 68,484 & 190.2 & 186.0 & 155--308 & 7.6 & 99.4 & 6.8 \\
    \pick 0.20 & 0.20 & 6 & 360 & 70,593 & 196.1 & 192.0 & 162--280 & 7.8 & 100.0 & 7.0 \\
    \pick 0.25 & 0.25 & 6 & 360 & 72,194 & 200.5 & 198.0 & 166--255 & 8.0 & 99.7 & 7.2 \\
    \midrule
    \place 0.05 & 0.05 & 6 & 360 & 62,306 & 173.1 & 172.0 & 155--400 & 6.9 & 88.0 & 6.2 \\
    \place 0.10 & 0.10 & 6 & 360 & 62,847 & 174.6 & 173.5 & 155--308 & 7.0 & 82.4 & 6.2 \\
    \place 0.15 & 0.15 & 6 & 360 & 64,544 & 179.3 & 179.0 & 156--279 & 7.2 & 84.7 & 6.4 \\
    \place 0.20 & 0.20 & 6 & 360 & 66,116 & 183.7 & 183.0 & 158--269 & 7.3 & 85.3 & 6.6 \\
    \place 0.25 & 0.25 & 6 & 360 & 68,767 & 191.0 & 190.0 & 159--234 & 7.6 & 87.4 & 6.8 \\
    \midrule
    \textcolor{black!55}{\pick seq $N{=}1$} & \textcolor{black!55}{0.05--0.15} & \textcolor{black!55}{6} & \textcolor{black!55}{120} & \textcolor{black!55}{31,161} & \textcolor{black!55}{259.7} & \textcolor{black!55}{259.0} & \textcolor{black!55}{233--320} & \textcolor{black!55}{10.4} & \textcolor{black!55}{82.8} & \textcolor{black!55}{3.1} \\
    \textcolor{black!55}{\pick seq $N{=}2$} & \textcolor{black!55}{0.05--0.15} & \textcolor{black!55}{6} & \textcolor{black!55}{120} & \textcolor{black!55}{59,419} & \textcolor{black!55}{495.2} & \textcolor{black!55}{489.0} & \textcolor{black!55}{464--900} & \textcolor{black!55}{19.8} & \textcolor{black!55}{71.9} & \textcolor{black!55}{5.9} \\
    \textcolor{black!55}{\pick seq $N{=}3$} & \textcolor{black!55}{0.05--0.15} & \textcolor{black!55}{6} & \textcolor{black!55}{120} & \textcolor{black!55}{87,302} & \textcolor{black!55}{727.5} & \textcolor{black!55}{717.0} & \textcolor{black!55}{684--1179} & \textcolor{black!55}{29.1} & \textcolor{black!55}{53.1} & \textcolor{black!55}{8.7} \\
    \pick seq, all $N$ &  & 18 & 360 & 177,882 & 494.1 & 489.0 & 233--1179 & 19.8 & 66.9 & 17.7 \\
    \midrule
    \textcolor{black!55}{\place seq $N{=}1$} & \textcolor{black!55}{0.05--0.15} & \textcolor{black!55}{6} & \textcolor{black!55}{120} & \textcolor{black!55}{27,562} & \textcolor{black!55}{229.7} & \textcolor{black!55}{225.0} & \textcolor{black!55}{206--411} & \textcolor{black!55}{9.2} & \textcolor{black!55}{80.5} & \textcolor{black!55}{2.7} \\
    \textcolor{black!55}{\place seq $N{=}2$} & \textcolor{black!55}{0.05--0.15} & \textcolor{black!55}{6} & \textcolor{black!55}{120} & \textcolor{black!55}{52,404} & \textcolor{black!55}{436.7} & \textcolor{black!55}{438.0} & \textcolor{black!55}{404--459} & \textcolor{black!55}{17.5} & \textcolor{black!55}{76.9} & \textcolor{black!55}{5.2} \\
    \textcolor{black!55}{\place seq $N{=}3$} & \textcolor{black!55}{0.05--0.15} & \textcolor{black!55}{6} & \textcolor{black!55}{120} & \textcolor{black!55}{79,485} & \textcolor{black!55}{662.4} & \textcolor{black!55}{659.0} & \textcolor{black!55}{625--750} & \textcolor{black!55}{26.5} & \textcolor{black!55}{63.5} & \textcolor{black!55}{7.9} \\
    \place seq, all $N$ &  & 18 & 360 & 159,451 & 442.9 & 438.0 & 206--750 & 17.7 & 72.9 & 15.9 \\
    \midrule
    Total & & 96 & 4,320 & 1,005,792 & 232.8 & 187.0 & 155--1179 & 9.3 & 87.3 & 100.0 \\
    \bottomrule
  \end{tabular}\end{adjustbox}
\end{table*}

\paragraph{Episode accounting.} Every evaluation run requests a fixed episode
budget per task. On the moving-object suites each episode draws the moving entity's belt
offset from a per-speed window whose bounds shift upstream as the belt speeds up,
$y \sim U(0.05 - 2s,\, 0.60 - 2s)$ at speed $s$. On \place this offset is added to a basket baseline that itself sits $4s$ upstream,
so the basket's start moves $6s$ upstream in all. The window is 0.55\,m wide at every speed, and its shift adds the same travel time at every speed,
2\,s on \pick and 6\,s on \place. The random-speed suites apply the same formula to the speed drawn for each
episode. Moving-object runs request 60 episodes per task, ten per layout across the six layout permutations.
Repeated-manipulation runs are instance-matched: repetition depths
1--5 request 60/30/20/15/12 episodes with step budgets growing from 500
to 2{,}100, about sixty instances per task and depth. Every benchmark run completes its full episode budget with no episode excluded. Suite scores average the tasks with equal weight. Differences quoted in the text are computed
from unrounded means and can differ from the difference of two displayed values by 0.1.

\paragraph{Start position and belt speed.} Because the start window shifts with the belt speed, the target's position
at reset already carries information about the speed, before anything has moved. Over the five trained speeds, the best guess of the speed from the
start position alone is right with probability 34.5\% on \pick and 63.6\% on \place, against 20.0\% by chance. The target is
in view at reset (at least 16 pixels of the base view) on only part of the starts, 43.1 to 86.7\% on the trained \pick belts and
on \place only at 0.05 and 0.10\,m/s (82.2\% and 28.9\%). Table~\ref{tab:startcut} asks whether success depends on this cue, from
per-episode outcomes of the rows of Tab.~\ref{tab:main}. Each contrast splits the starts into two groups and gives the SR
of the first minus that of the second. The difference is taken within each belt or speed band and then averaged, so differences between belts
or between speed bands do not enter it. The \textsc{ambiguous} contrast compares the starts inside the start windows of the largest number of trained speeds,
where the position says least about the speed, with the other starts. The \textsc{in view} contrast repeats it on the starts with the target
in view. The \textsc{misleading} contrast, on the interp suites, compares the half of the starts whose position implies a speed furthest
from the drawn one with the other half. A policy that reads the speed off the start
position would score lower on the first group. The two groups also differ in geometry, so the entries are diagnostics
and not causal estimates.

None of the three contrasts of \pid has its interval below zero, with or without RTC. The same holds for the three rows with a second frame,
for DynamicVLA and for PUMA. All 25 intervals that lie below zero, of 78, belong to the six native-input rows. On \place at
0.05\,m/s with the target in view, five of these six rows score 21.1 to 32.0 points lower on the starts inside two start windows.
The three models that also have a second-frame row have 3 to 6 of the six intervals of their native row below zero. The \place \textsc{ambiguous}
column averages the 0.05 and 0.25\,m/s belts. No target is in view at reset on the faster belt, so a contrast there cannot come
from a target seen in the first frame. On 0.05\,m/s alone the \pid contrast is $+0.7$ [$-2.8$, $+3.8$] instead of $+6.7$ [$+3.9$, $+9.7$].
Intervals are 95\% percentile bootstrap intervals over starts, not adjusted for the number of contrasts.

Because the start window follows the belt speed, part of each extrap suite's start window lies outside the windows of all five trained speeds, upstream on the fast suites and downstream on the slow ones. This holds for 9.7\% (fast) and 12.2\%
(slow) of the starts on \pick and for 28.3\% and 27.2\% on \place, where the window moves three times as fast with the speed. The
interp suites stay inside the trained windows. The Extrap columns of Tab.~\ref{tab:main} therefore test a new speed together with
a new start position. On the fast \place suite the new start position matters. On its starts outside the trained windows, 10 of the 13 rows score lower than on the rest of the suite with the interval below zero (\pid 33.3\% against 76.6\%). The mean speed of the two groups differs little (0.284 against 0.272\,m/s). On the other three extrap suites no row has an interval below zero. On the two slow ones, where the starts outside the
trained windows are also the slower episodes, 5 (\pick) and 6 (\place) of the 13 rows have an interval above zero.

\begin{table*}
  \centering
  \caption{Start-position contrasts for the rows of Tab.~\ref{tab:main}, each the SR on a first group of starts minus the SR on a second (points), with its 95\% bootstrap interval.
  \textsc{ambiguous}: the starts that fit the largest number of trained speeds (five on \pick, two on \place) against the other starts, averaged over the trained belts listed (m/s).
  \textsc{in view}: the \textsc{ambiguous} contrast on the starts with the target in view at reset, on the belts with enough of them.
  \textsc{misleading}: on the interp suites, the half of the starts whose position implies a speed furthest from the drawn one against the other half, averaged over four speed bands.
  A policy that reads the speed off the start position would score lower on the first group (negative values).
  $^{\circ}$\,Near ceiling or floor, both groups at or above 97.5\% or both at or below 2.5\%. $^{\S}$\,As in Tab.~\ref{tab:main}.}
  \label{tab:startcut}
  \small
  \setlength{\tabcolsep}{4pt}
  \begin{adjustbox}{max width=0.94\textwidth}
  \begin{tabular}{@{}ll rrr@{}}
    \toprule
    Model & Input & \textsc{ambiguous} & \textsc{in view} & \textsc{misleading} \\
    \midrule
    \multicolumn{5}{@{}l@{}}{\pick{}\quad{\scriptsize \textsc{ambiguous} on belts 0.05, 0.10, 0.15, 0.20, 0.25; \textsc{in view} on 0.05, 0.10, 0.15, 0.20, 0.25; \textsc{misleading} on interp}} \\
    \addlinespace[2pt]
    OpenVLA-OFT & 1 frame & $+4.7$\,{\scriptsize[$-0.5$, $+9.8$]} & $+3.9$\,{\scriptsize[$-2.0$, $+10.0$]} & $-9.8$\,{\scriptsize[$-16.6$, $-3.1$]} \\
    $\pi_{0.5}$ & 1 frame & $-14.1$\,{\scriptsize[$-18.1$, $-10.0$]} & $-7.5$\,{\scriptsize[$-11.9$, $-3.0$]} & $-5.0$\,{\scriptsize[$-13.4$, $+3.6$]} \\
    GR00T N1.6 & 1 frame & $-3.7$\,{\scriptsize[$-7.0$, $-0.4$]} & $-6.7$\,{\scriptsize[$-10.4$, $-3.0$]} & $-7.9$\,{\scriptsize[$-15.3$, $-0.3$]} \\
    GR00T N1.7 & 1 frame & $-1.0$\,{\scriptsize[$-4.7$, $+2.5$]} & $-4.7$\,{\scriptsize[$-8.6$, $-0.7$]} & $-6.2$\,{\scriptsize[$-13.2$, $+1.1$]} \\
    RLDX & 4-frame clip & $-3.9$\,{\scriptsize[$-7.3$, $-0.6$]} & $-6.4$\,{\scriptsize[$-10.1$, $-2.9$]} & $-16.1$\,{\scriptsize[$-23.6$, $-9.1$]} \\
    VLANeXt & 1 frame + state window & $+0.8$\,{\scriptsize[$-0.6$, $+2.1$]} & $+1.0$\,{\scriptsize[$-0.6$, $+2.5$]} & $-2.1$\,{\scriptsize[$-5.0$, $+0.6$]} \\
    \addlinespace[3pt]
    GR00T N1.6 & 2 frames & $+6.3$\,{\scriptsize[$+1.9$, $+10.9$]} & $-4.0$\,{\scriptsize[$-9.2$, $+1.0$]} & $-4.1$\,{\scriptsize[$-12.4$, $+4.4$]} \\
    OpenVLA-OFT & 2 frames & $+5.8$\,{\scriptsize[$+1.8$, $+9.8$]} & $+3.9$\,{\scriptsize[$-0.5$, $+8.3$]} & $+4.8$\,{\scriptsize[$-0.3$, $+10.1$]} \\
    $\pi_{0.5}$ & 2 frames & $+5.5$\,{\scriptsize[$+3.5$, $+7.4$]} & $+0.7$\,{\scriptsize[$-1.4$, $+2.7$]} & $-0.8$\,{\scriptsize[$-5.3$, $+3.7$]} \\
    \addlinespace[3pt]
    DynamicVLA & 2 frames & $+5.4$\,{\scriptsize[$+3.7$, $+7.1$]} & $+2.7$\,{\scriptsize[$+0.9$, $+4.5$]} & $-0.7$\,{\scriptsize[$-5.8$, $+3.7$]} \\
    PUMA$^{\S}$ & 5-frame flow & $+5.7$\,{\scriptsize[$+1.6$, $+9.7$]} & $+3.3$\,{\scriptsize[$-1.6$, $+8.0$]} & $-4.8$\,{\scriptsize[$-12.7$, $+3.7$]} \\
    \addlinespace[3pt]
    $\pi_{\Delta}$ (ours) & 3 frames as $\Delta I_{2,8}$ & $+2.6$\,{\scriptsize[$+1.5$, $+3.6$]} & $+0.5$\,{\scriptsize[$-0.5$, $+1.5$]}\rlap{$^{\circ}$} & $-0.3$\,{\scriptsize[$-3.4$, $+2.7$]} \\
    \quad + RTC & same inputs & $+1.9$\,{\scriptsize[$+0.9$, $+2.8$]} & $+0.5$\,{\scriptsize[$-0.5$, $+1.4$]}\rlap{$^{\circ}$} & $+0.1$\,{\scriptsize[$-2.4$, $+2.4$]}\rlap{$^{\circ}$} \\
    \midrule
    \multicolumn{5}{@{}l@{}}{\place{}\quad{\scriptsize \textsc{ambiguous} on belts 0.05, 0.25; \textsc{in view} on 0.05; \textsc{misleading} on interp}} \\
    \addlinespace[2pt]
    OpenVLA-OFT & 1 frame & $-17.5$\,{\scriptsize[$-24.4$, $-10.8$]} & $-32.0$\,{\scriptsize[$-42.3$, $-21.3$]} & $-5.8$\,{\scriptsize[$-13.7$, $+2.7$]} \\
    $\pi_{0.5}$ & 1 frame & $-17.2$\,{\scriptsize[$-22.4$, $-11.5$]} & $-22.5$\,{\scriptsize[$-30.7$, $-14.1$]} & $-10.8$\,{\scriptsize[$-19.9$, $-2.8$]} \\
    GR00T N1.6 & 1 frame & $-14.8$\,{\scriptsize[$-19.9$, $-9.8$]} & $-31.9$\,{\scriptsize[$-39.2$, $-24.4$]} & $-10.7$\,{\scriptsize[$-18.3$, $-2.3$]} \\
    GR00T N1.7 & 1 frame & $-12.3$\,{\scriptsize[$-17.1$, $-7.5$]} & $-21.1$\,{\scriptsize[$-29.0$, $-13.4$]} & $-15.3$\,{\scriptsize[$-22.6$, $-7.2$]} \\
    RLDX & 4-frame clip & $-24.0$\,{\scriptsize[$-28.6$, $-19.3$]} & $-24.0$\,{\scriptsize[$-30.2$, $-18.1$]} & $-18.5$\,{\scriptsize[$-26.5$, $-9.9$]} \\
    VLANeXt & 1 frame + state window & $-1.5$\,{\scriptsize[$-3.1$, $-0.1$]} & $-2.7$\,{\scriptsize[$-6.0$, $+0.3$]} & $-1.1$\,{\scriptsize[$-2.7$, $+0.4$]}\rlap{$^{\circ}$} \\
    \addlinespace[3pt]
    GR00T N1.6 & 2 frames & $+20.7$\,{\scriptsize[$+15.2$, $+26.0$]} & $+6.5$\,{\scriptsize[$-0.6$, $+13.3$]} & $+7.5$\,{\scriptsize[$-1.3$, $+16.0$]} \\
    OpenVLA-OFT & 2 frames & $+0.8$\,{\scriptsize[$-5.9$, $+7.6$]} & $+8.5$\,{\scriptsize[$-2.5$, $+18.1$]} & $+3.4$\,{\scriptsize[$-5.0$, $+13.2$]} \\
    $\pi_{0.5}$ & 2 frames & $+11.8$\,{\scriptsize[$+8.5$, $+15.4$]} & $+0.4$\,{\scriptsize[$-2.6$, $+3.5$]} & $+6.2$\,{\scriptsize[$+1.0$, $+11.6$]} \\
    \addlinespace[3pt]
    DynamicVLA & 2 frames & $+8.6$\,{\scriptsize[$+5.0$, $+12.3$]} & $+0.2$\,{\scriptsize[$-4.1$, $+3.6$]} & $+0.6$\,{\scriptsize[$-4.6$, $+6.1$]} \\
    PUMA$^{\S}$ & 5-frame flow & $+8.3$\,{\scriptsize[$+3.2$, $+14.0$]} & $+2.4$\,{\scriptsize[$-3.5$, $+8.7$]} & $-3.0$\,{\scriptsize[$-9.6$, $+3.6$]} \\
    \addlinespace[3pt]
    $\pi_{\Delta}$ (ours) & 3 frames as $\Delta I_{2,8}$ & $+6.7$\,{\scriptsize[$+3.9$, $+9.7$]} & $+0.2$\,{\scriptsize[$-4.3$, $+3.6$]} & $+1.4$\,{\scriptsize[$-3.2$, $+6.0$]} \\
    \quad + RTC & same inputs & $+3.3$\,{\scriptsize[$+0.4$, $+6.0$]} & $-0.4$\,{\scriptsize[$-4.8$, $+2.9$]} & $-0.6$\,{\scriptsize[$-4.7$, $+3.2$]} \\
    \bottomrule
  \end{tabular}\end{adjustbox}
\end{table*}

\paragraph{Axis-scoped SR.} The moving-object and
repeated-manipulation axes score different events, latched
geometric success versus dwell-and-matching (Sec.~\ref{sec:metrics}),
so an SR is read within its axis. The ten-column means in this paper are equally weighted averages of the ten benchmark settings, not a common success probability.

\paragraph{Seeding.} Each task name is hashed to a base seed, and episode $i$ of the task uses that seed plus $i$. The same seed initializes NumPy, Python and the
environment, so a (task, episode) pair reproduces its initial state, belt-speed draw and layout assignment on any machine.
The JAX-based policy is not bit-reproducible at a fixed sampling key, so its runs carry a floating-point residual. Every head that samples
action noise is read over two noise seeds on every column. OpenVLA-OFT (deterministic decoding) and PUMA are single runs. So are the diagnostics that re-evaluate a row: the failure-analysis runs of Tab.~\ref{tab:forensics} and the delay sweeps.
For VLANeXt and DynamicVLA our server sets the flow-matching noise seed, so both follow the two-seed convention. Every model variant is a single training run except the second runs of Tab.~\ref{tab:seed2}, so the seeds averaged in the tables are evaluation-side (episode seeds and sampling noise).

\paragraph{Latency calibration.} The latency $\ell$ of Sec.~\ref{sec:protocol} is measured over the twelve training suites on one NVIDIA A100 40GB, in the serving configuration of Tab.~\ref{tab:serving}. The stacks are the models' released PyTorch or JAX
inference paths at batch size one, without quantization or TensorRT engines, and the JAX stack is jit-compiled as released.
Variants with modified image inputs are measured under their own input pipelines, either directly or as a paired difference
against a reference. Each $\pi_{0.5}$ recipe variant is probed against the ten-step single-window $\Delta I_2$ variant of Tab.~\ref{tab:ladder} (105.2\,ms, measured directly) in three rounds on matched nodes, and its $\ell$ is 105.2\,ms plus the median of the three differences.
\begin{figure*}[t]
  \centering
  \includegraphics[width=0.9\textwidth]{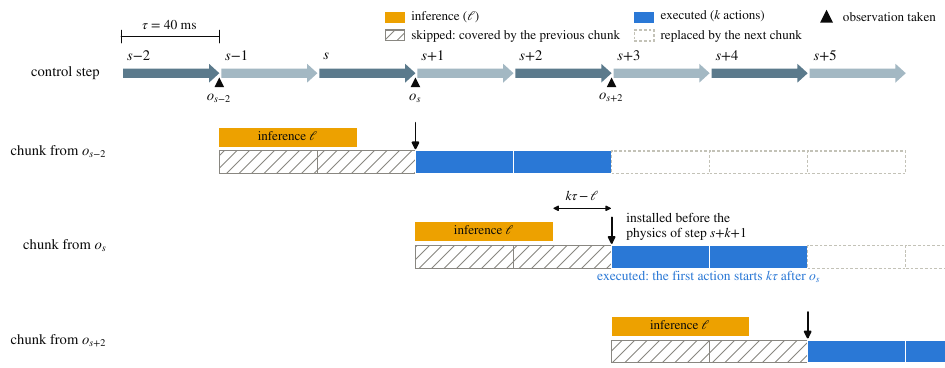}
  \caption{Chunk installation under the delay rule, drawn for $\ell = 1.4\,\tau$ ($k{=}2$). Each thick arrow is the physics of one control step; the observation $o_s$ is taken at the end of step $s$, at $40s$\,ms. The vertical black arrow marks the installation, $k$ steps after the chunk's observation.}
  \label{fig:install}
\end{figure*}
Tab.~\ref{tab:serving} lists the serving configuration of every row of Tab.~\ref{tab:main}.
\begin{table*}
  \centering
  \caption{Serving configuration behind Tab.~\ref{tab:main}: one A100-SXM4-40GB, batch one, one request in flight, no quantization.
  Steps = sampling steps per call (none for regression heads). Path: the released inference code, or the default / fast $\pi_{0.5}$ paths of
  Sec.~\ref{sec:recipe-serve}; opt. = DynamicVLA's released optimized tiers (compiled denoising step, batched vision tower). $H$ = served chunk length.}
  \label{tab:serving}
  \small
  \setlength{\tabcolsep}{4pt}
  \begin{adjustbox}{max width=0.94\textwidth}
  \begin{tabular}{@{}llllrrr@{}}
    \toprule
    Model & Precision & Compiled & Steps & Path & $H$ & $\ell$ / $k$ \\
    \midrule
    OpenVLA-OFT, 1 frame & bf16 & no & -- & released & 8 & 162.0 / 5 \\
    OpenVLA-OFT, 2 frames & bf16 & no & -- & released & 8 & 205.0 / 6 \\
    $\pi_{0.5}$, 1 frame & bf16 & XLA jit & 10 & default & 10 & 92.0 / 3 \\
    $\pi_{0.5}$, 2 frames & bf16 & XLA jit & 10 & default & 10 & 101.0 / 3 \\
    GR00T N1.6, 1 frame & bf16 & no & 4 & released & 16 & 228.0 / 6 \\
    GR00T N1.6, 2 frames & bf16 & no & 4 & released & 16 & 248.0 / 7 \\
    GR00T N1.7 & bf16 & no & 4 & released & 16 & 252.0 / 7 \\
    RLDX & bf16 & no & 4 & released & 16 & 262.0 / 7 \\
    VLANeXt & bf16 & no & 5 & released & 8 & 333.0 / 9 \\
    DynamicVLA & mixed bf16 / fp32 & compiled & 10 & released, opt. & 20 & 86.9 / 3 \\
    PUMA & bf16 (fp32 head) & no & -- & released & 8 & 166.1 / 5 \\
    \pid & bf16 & XLA jit & 2 & fast & 10 & 69.9 / 2 \\
    \pid{} + RTC & bf16 & XLA jit & 2 & fast & 10 & 77.2 / 2 \\
    \bottomrule
  \end{tabular}\end{adjustbox}
\end{table*}

\paragraph{Chunk installation.} The observation of control step $s$ is taken after that
step's physics, at $40 s$\,ms of simulated time (Figure~\ref{fig:install}). As in Sec.~\ref{sec:protocol}, a chunk requested from it is installed before the physics of step $s{+}k{+}1$. The client skips the chunk's first $k$ actions, which align to steps $s{+}1$ to $s{+}k$ already covered by the previous chunk. It applies the next action at step $s{+}k{+}1$ and from that index on replaces the previous chunk's remaining buffered actions (a mid-chunk swap; the default protocol has no commitment gate). The first new action therefore starts $k \times
40$\,ms after its observation and ends $(k{+}1) \times 40$\,ms after it. Its start is later than $\ell$ by $k \times 40 - \ell$\,ms, between 0 and 40\,ms.
The next inference starts from the observation of step $s{+}k$. Once $k$ reaches or exceeds the chunk length, the client installs the new chunk's last action and holds it until the next chunk arrives. The observation age of the executed action returns to $k$ steps at each installation and grows within the update period; it does not accumulate across chunks.

\section{Per-Suite Results}
\label{app:persuite}

Tab.~\ref{tab:persuite} lists the per-suite scores behind every model row of Tab.~\ref{tab:main}. The mixed suite is not trained on. It has one task per family at depth three, with one instance each of three of the six object types, and 20 episodes per run.
\begin{table*}
  \centering
  \caption{Per-suite SR (\%) behind every model row of Tab.~\ref{tab:main}, \pick and \place on adjacent rows. Trained belt speeds in m/s;
  shaded columns are evaluation-only: slow / fast = the extrap-slow and extrap-fast suites, repetition depths $N{=}4,5$, and the pause at
  depth 3; interp (random speeds between the trained ones) and mixed (three object types at depth 3) are diagnostic suites outside the
  benchmark. Repetition columns come from the seq-eval suite, separate evaluations from the Seq columns of Tab.~\ref{tab:main}. Seeds as in Tab.~\ref{tab:main}. $^{\dagger}$OpenVLA-OFT decodes the
  random-speed suites with the 0.15\,m/s suite's statistics. $^{\S}$PUMA without the future-prediction objective.}
  \label{tab:persuite}
  \small
  \setlength{\tabcolsep}{2.8pt}
  \begin{adjustbox}{max width=0.94\textwidth}
  \begin{tabular}{ll rrrrr rrr rrrrr rr}
    \toprule
    & & \multicolumn{5}{c}{Trained belt speed} & \multicolumn{1}{c}{Interp.} & \multicolumn{2}{c}{Extrap.\ speed} & \multicolumn{5}{c}{Repetition depth $N$} & \multicolumn{2}{c}{Depth 3} \\
    \cmidrule(lr){3-7} \cmidrule(lr){8-8} \cmidrule(lr){9-10} \cmidrule(lr){11-15} \cmidrule(lr){16-17}
    Model & Family & 0.05 & 0.10 & 0.15 & 0.20 & 0.25 & \cellcolor{gray!12}random & \cellcolor{gray!12}slow & \cellcolor{gray!12}fast & 1 & 2 & 3 & \cellcolor{gray!12}4 & \cellcolor{gray!12}5 & \cellcolor{gray!12}pause & \cellcolor{gray!12}mixed \\
    \midrule
    OpenVLA-OFT & \textsc{pick} & 46.9 & 53.1 & 30.0 & 61.4 & 47.2 & \cellcolor{gray!12}13.6\rlap{$^{\dagger}$} & \cellcolor{gray!12}10.6\rlap{$^{\dagger}$} & \cellcolor{gray!12}0.0\rlap{$^{\dagger}$} & 70.6 & 27.8 & 12.5 & \cellcolor{gray!12}3.3 & \cellcolor{gray!12}5.6 & \cellcolor{gray!12}5.8 & \cellcolor{gray!12}15.0 \\
     & \textsc{place} & 35.3 & 69.2 & 68.3 & 58.1 & 43.6 & \cellcolor{gray!12}40.3\rlap{$^{\dagger}$} & \cellcolor{gray!12}7.2\rlap{$^{\dagger}$} & \cellcolor{gray!12}0.3\rlap{$^{\dagger}$} & 44.4 & 35.6 & 22.5 & \cellcolor{gray!12}3.3 & \cellcolor{gray!12}0.0 & \cellcolor{gray!12}14.2 & \cellcolor{gray!12}10.0 \\
    \addlinespace[1pt]
    $\pi_{0.5}$ & \textsc{pick} & 61.9 & 53.8 & 35.7 & 33.8 & 46.5 & \cellcolor{gray!12}44.2 & \cellcolor{gray!12}38.9 & \cellcolor{gray!12}31.7 & 67.8 & 35.0 & 15.8 & \cellcolor{gray!12}12.2 & \cellcolor{gray!12}8.3 & \cellcolor{gray!12}12.1 & \cellcolor{gray!12}27.5 \\
     & \textsc{place} & 23.8 & 52.4 & 70.7 & 51.9 & 32.1 & \cellcolor{gray!12}51.1 & \cellcolor{gray!12}10.3 & \cellcolor{gray!12}21.7 & 51.1 & 48.9 & 40.4 & \cellcolor{gray!12}15.0 & \cellcolor{gray!12}9.7 & \cellcolor{gray!12}25.4 & \cellcolor{gray!12}45.0 \\
    \addlinespace[1pt]
    GR00T N1.6 & \textsc{pick} & 33.3 & 32.2 & 18.3 & 18.6 & 10.6 & \cellcolor{gray!12}25.4 & \cellcolor{gray!12}16.9 & \cellcolor{gray!12}2.8 & 50.1 & 11.9 & 4.6 & \cellcolor{gray!12}2.2 & \cellcolor{gray!12}0.7 & \cellcolor{gray!12}0.4 & \cellcolor{gray!12}0.0 \\
     & \textsc{place} & 20.6 & 41.1 & 47.6 & 37.9 & 23.2 & \cellcolor{gray!12}33.5 & \cellcolor{gray!12}9.6 & \cellcolor{gray!12}12.5 & 52.6 & 45.0 & 35.4 & \cellcolor{gray!12}7.2 & \cellcolor{gray!12}1.4 & \cellcolor{gray!12}7.5 & \cellcolor{gray!12}32.5 \\
    \addlinespace[1pt]
    GR00T N1.7 & \textsc{pick} & 28.8 & 27.6 & 18.2 & 19.2 & 7.4 & \cellcolor{gray!12}21.1 & \cellcolor{gray!12}16.9 & \cellcolor{gray!12}2.4 & 34.6 & 3.9 & 2.5 & \cellcolor{gray!12}0.6 & \cellcolor{gray!12}1.4 & \cellcolor{gray!12}0.8 & \cellcolor{gray!12}0.0 \\
     & \textsc{place} & 19.4 & 37.2 & 37.8 & 33.2 & 19.9 & \cellcolor{gray!12}30.4 & \cellcolor{gray!12}10.1 & \cellcolor{gray!12}13.5 & 55.1 & 43.9 & 34.6 & \cellcolor{gray!12}2.2 & \cellcolor{gray!12}0.0 & \cellcolor{gray!12}7.9 & \cellcolor{gray!12}17.5 \\
    \addlinespace[1pt]
    RLDX & \textsc{pick} & 27.6 & 24.9 & 16.2 & 13.6 & 13.6 & \cellcolor{gray!12}21.4 & \cellcolor{gray!12}19.2 & \cellcolor{gray!12}6.1 & 26.5 & 4.7 & 0.8 & \cellcolor{gray!12}0.0 & \cellcolor{gray!12}0.0 & \cellcolor{gray!12}0.4 & \cellcolor{gray!12}0.0 \\
     & \textsc{place} & 13.5 & 39.3 & 52.4 & 41.7 & 27.4 & \cellcolor{gray!12}37.8 & \cellcolor{gray!12}6.5 & \cellcolor{gray!12}11.5 & 33.9 & 27.5 & 14.6 & \cellcolor{gray!12}0.6 & \cellcolor{gray!12}0.0 & \cellcolor{gray!12}11.2 & \cellcolor{gray!12}5.0 \\
    \addlinespace[1pt]
    VLANeXt & \textsc{pick} & 7.5 & 5.0 & 1.0 & 0.0 & 0.0 & \cellcolor{gray!12}3.2 & \cellcolor{gray!12}7.4 & \cellcolor{gray!12}0.0 & 0.3 & 0.0 & 0.0 & \cellcolor{gray!12}0.0 & \cellcolor{gray!12}0.0 & \cellcolor{gray!12}0.0 & \cellcolor{gray!12}0.0 \\
     & \textsc{place} & 3.8 & 1.1 & 0.8 & 0.3 & 0.0 & \cellcolor{gray!12}1.1 & \cellcolor{gray!12}1.7 & \cellcolor{gray!12}0.0 & 0.8 & 0.0 & 0.0 & \cellcolor{gray!12}0.0 & \cellcolor{gray!12}0.0 & \cellcolor{gray!12}0.0 & \cellcolor{gray!12}0.0 \\
    \midrule
    GR00T N1.6 2 frames & \textsc{pick} & 79.2 & 66.0 & 40.7 & 32.1 & 34.7 & \cellcolor{gray!12}52.5 & \cellcolor{gray!12}40.1 & \cellcolor{gray!12}17.1 & 38.1 & 11.9 & 6.2 & \cellcolor{gray!12}1.7 & \cellcolor{gray!12}1.4 & \cellcolor{gray!12}0.0 & \cellcolor{gray!12}5.0 \\
     & \textsc{place} & 80.1 & 75.3 & 76.2 & 62.2 & 50.1 & \cellcolor{gray!12}67.8 & \cellcolor{gray!12}32.1 & \cellcolor{gray!12}35.0 & 79.2 & 60.8 & 48.3 & \cellcolor{gray!12}3.3 & \cellcolor{gray!12}0.0 & \cellcolor{gray!12}8.8 & \cellcolor{gray!12}35.0 \\
    \addlinespace[1pt]
    OpenVLA-OFT 2 frames & \textsc{pick} & 51.7 & 38.9 & 8.6 & 8.9 & 8.1 & \cellcolor{gray!12}8.6\rlap{$^{\dagger}$} & \cellcolor{gray!12}8.1\rlap{$^{\dagger}$} & \cellcolor{gray!12}0.0\rlap{$^{\dagger}$} & 52.2 & 14.4 & 5.8 & \cellcolor{gray!12}0.0 & \cellcolor{gray!12}1.4 & \cellcolor{gray!12}0.8 & \cellcolor{gray!12}0.0 \\
     & \textsc{place} & 68.9 & 67.5 & 59.7 & 50.6 & 35.3 & \cellcolor{gray!12}51.4\rlap{$^{\dagger}$} & \cellcolor{gray!12}42.5\rlap{$^{\dagger}$} & \cellcolor{gray!12}3.3\rlap{$^{\dagger}$} & 44.4 & 20.0 & 6.7 & \cellcolor{gray!12}2.2 & \cellcolor{gray!12}0.0 & \cellcolor{gray!12}9.2 & \cellcolor{gray!12}0.0 \\
    \addlinespace[1pt]
    $\pi_{0.5}$ 2 frames & \textsc{pick} & 97.9 & 97.9 & 93.2 & 87.8 & 83.8 & \cellcolor{gray!12}91.2 & \cellcolor{gray!12}66.9 & \cellcolor{gray!12}67.1 & 79.7 & 67.8 & 48.3 & \cellcolor{gray!12}43.3 & \cellcolor{gray!12}25.7 & \cellcolor{gray!12}37.9 & \cellcolor{gray!12}42.5 \\
     & \textsc{place} & 96.5 & 95.0 & 95.3 & 90.1 & 81.4 & \cellcolor{gray!12}90.1 & \cellcolor{gray!12}38.1 & \cellcolor{gray!12}54.0 & 84.0 & 76.1 & 72.5 & \cellcolor{gray!12}40.6 & \cellcolor{gray!12}27.8 & \cellcolor{gray!12}46.2 & \cellcolor{gray!12}65.0 \\
    \midrule
    DynamicVLA & \textsc{pick} & 92.8 & 96.9 & 95.7 & 93.6 & 91.9 & \cellcolor{gray!12}93.2 & \cellcolor{gray!12}63.1 & \cellcolor{gray!12}61.0 & 86.5 & 69.2 & 56.2 & \cellcolor{gray!12}44.4 & \cellcolor{gray!12}34.0 & \cellcolor{gray!12}22.5 & \cellcolor{gray!12}35.0 \\
     & \textsc{place} & 95.6 & 95.3 & 92.5 & 91.1 & 86.4 & \cellcolor{gray!12}90.4 & \cellcolor{gray!12}47.5 & \cellcolor{gray!12}44.4 & 89.6 & 86.1 & 78.3 & \cellcolor{gray!12}21.7 & \cellcolor{gray!12}2.1 & \cellcolor{gray!12}32.1 & \cellcolor{gray!12}72.5 \\
    \addlinespace[1pt]
    PUMA$^{\S}$ & \textsc{pick} & 91.1 & 87.8 & 75.3 & 61.1 & 46.1 & \cellcolor{gray!12}75.6 & \cellcolor{gray!12}75.3 & \cellcolor{gray!12}21.9 & 72.5 & 45.6 & 25.0 & \cellcolor{gray!12}12.2 & \cellcolor{gray!12}4.2 & \cellcolor{gray!12}13.3 & \cellcolor{gray!12}15.0 \\
     & \textsc{place} & 90.6 & 90.6 & 85.3 & 85.6 & 75.6 & \cellcolor{gray!12}87.2 & \cellcolor{gray!12}76.7 & \cellcolor{gray!12}48.6 & 83.3 & 69.4 & 45.0 & \cellcolor{gray!12}2.2 & \cellcolor{gray!12}1.4 & \cellcolor{gray!12}15.0 & \cellcolor{gray!12}40.0 \\
    \midrule
    $\pi_{\Delta}$ (ours) & \textsc{pick} & 98.9 & 98.9 & 97.8 & 97.5 & 94.3 & \cellcolor{gray!12}96.5 & \cellcolor{gray!12}95.6 & \cellcolor{gray!12}83.1 & 87.5 & 73.9 & 62.5 & \cellcolor{gray!12}62.8 & \cellcolor{gray!12}52.8 & \cellcolor{gray!12}52.5 & \cellcolor{gray!12}40.0 \\
     & \textsc{place} & 97.2 & 95.7 & 94.7 & 94.3 & 89.7 & \cellcolor{gray!12}93.1 & \cellcolor{gray!12}70.1 & \cellcolor{gray!12}64.3 & 89.2 & 84.2 & 84.2 & \cellcolor{gray!12}67.2 & \cellcolor{gray!12}61.8 & \cellcolor{gray!12}47.5 & \cellcolor{gray!12}82.5 \\
    \addlinespace[1pt]
    \quad + RTC & \textsc{pick} & 98.9 & 99.2 & 97.9 & 97.9 & 96.1 & \cellcolor{gray!12}97.6 & \cellcolor{gray!12}95.7 & \cellcolor{gray!12}83.5 & 86.0 & 73.9 & 65.4 & \cellcolor{gray!12}62.2 & \cellcolor{gray!12}53.5 & \cellcolor{gray!12}50.8 & \cellcolor{gray!12}35.0 \\
     & \textsc{place} & 97.1 & 95.1 & 95.3 & 95.1 & 92.1 & \cellcolor{gray!12}95.3 & \cellcolor{gray!12}71.0 & \cellcolor{gray!12}72.6 & 90.4 & 85.0 & 82.5 & \cellcolor{gray!12}71.1 & \cellcolor{gray!12}61.1 & \cellcolor{gray!12}49.2 & \cellcolor{gray!12}85.0 \\
    \bottomrule
  \end{tabular}\end{adjustbox}
\end{table*}

\paragraph{Confidence intervals.} Tabs.~\ref{tab:ci_main} and~\ref{tab:ci_recipe} give 95\% bootstrap intervals for every model row
of Tab.~\ref{tab:main} and for Tab.~\ref{tab:recipe}a. Resampling the per-task difference instead, the lead of \pid over the best other model of Tab.~\ref{tab:main} excludes zero in seven of
the ten columns and includes zero on held-out speed \place, seq \place and pause \place.
\begin{table*}
  \centering
  \caption{95\% bootstrap confidence intervals for the model rows of Tab.~\ref{tab:main} (SR \%, mean with the offsets to the 2.5th and 97.5th percentiles of the resampled means).
  Resampling unit = the task (one object type in one suite), noise seeds pooled as in the table (a unit's value is its seed-mean SR); units per column: Belt 30, Extrap 12, Seq 18, Unseen depth 12, Pause 6; 10,000 resamples. $k$, $^{\dagger}$, $^{\ddagger}$ and $^{\S}$ as in Tab.~\ref{tab:main}.}
  \label{tab:ci_main}
  \small
  \setlength{\tabcolsep}{3pt}
  \begin{adjustbox}{max width=0.94\textwidth}
  \begin{tabular}{llr rr >{\columncolor{black!7}}r>{\columncolor{black!7}}r rr >{\columncolor{black!7}}r>{\columncolor{black!7}}r >{\columncolor{black!7}}r>{\columncolor{black!7}}r}
    \toprule
    & & & \multicolumn{2}{c}{Belt} & \multicolumn{2}{c}{Extrap} & \multicolumn{2}{c}{Seq} & \multicolumn{2}{c}{Unseen depth} & \multicolumn{2}{c}{Pause} \\
    \cmidrule(lr){4-5} \cmidrule(lr){6-7} \cmidrule(lr){8-9} \cmidrule(lr){10-11} \cmidrule(lr){12-13}
    Model & Input & $k$ & \pick & \place & \pick & \place & \pick & \place & \pick & \place & \pick & \place \\
    \midrule
    OpenVLA-OFT & 1 frame & 5\rlap{$^{\ddagger}$} & 47.7$^{+5.3}_{-5.3}$ & 54.9$^{+6.2}_{-6.3}$ & 5.3$^{+3.9}_{-3.5}$\rlap{$^{\dagger}$} & 3.7$^{+2.9}_{-2.4}$\rlap{$^{\dagger}$} & 36.9$^{+13.2}_{-12.5}$ & 34.2$^{+7.4}_{-7.7}$ & 4.4$^{+3.1}_{-2.6}$ & 1.7$^{+2.8}_{-1.7}$ & 5.8$^{+5.0}_{-4.2}$ & 14.2$^{+7.5}_{-5.8}$ \\
    $\pi_{0.5}$ & 1 frame & 3 & 46.3$^{+5.3}_{-4.9}$ & 46.2$^{+6.6}_{-6.5}$ & 35.3$^{+6.9}_{-7.2}$ & 16.0$^{+4.9}_{-5.1}$ & 39.5$^{+13.1}_{-12.3}$ & 46.8$^{+7.2}_{-7.2}$ & 10.3$^{+8.9}_{-7.3}$ & 12.4$^{+8.8}_{-7.0}$ & 12.1$^{+9.6}_{-7.9}$ & 25.4$^{+14.6}_{-12.1}$ \\
    GR00T N1.6 & 1 frame & 6 & 22.6$^{+5.2}_{-4.3}$ & 34.1$^{+4.5}_{-4.4}$ & 9.9$^{+6.6}_{-5.1}$ & 11.0$^{+2.3}_{-2.2}$ & 22.2$^{+10.2}_{-9.4}$ & 44.4$^{+9.8}_{-9.5}$ & 1.5$^{+2.2}_{-1.5}$ & 4.3$^{+6.4}_{-4.0}$ & 0.4$^{+0.8}_{-0.4}$ & 7.5$^{+5.4}_{-4.6}$ \\
    GR00T N1.7 & 1 frame & 7 & 20.2$^{+4.5}_{-4.1}$ & 29.5$^{+4.0}_{-3.7}$ & 9.7$^{+4.4}_{-4.3}$ & 11.8$^{+2.3}_{-2.4}$ & 13.7$^{+7.5}_{-6.9}$ & 44.5$^{+9.1}_{-9.4}$ & 1.0$^{+1.7}_{-1.0}$ & 1.1$^{+1.9}_{-1.1}$ & 0.8$^{+0.8}_{-0.8}$ & 7.9$^{+2.5}_{-2.9}$ \\
    RLDX & 4-frame clip & 7 & 19.2$^{+3.4}_{-3.0}$ & 34.8$^{+5.8}_{-5.8}$ & 12.6$^{+5.1}_{-4.4}$ & 9.0$^{+3.3}_{-3.1}$ & 10.7$^{+6.0}_{-5.5}$ & 25.3$^{+8.8}_{-8.9}$ & 0.0$^{+0.0}_{-0.0}$ & 0.3$^{+0.6}_{-0.3}$ & 0.4$^{+0.8}_{-0.4}$ & 11.2$^{+7.9}_{-7.5}$ \\
    VLANeXt & 1 frame + state window & 9\rlap{$^{\ddagger}$} & 2.7$^{+1.3}_{-1.2}$ & 1.2$^{+0.6}_{-0.5}$ & 3.7$^{+2.8}_{-2.5}$ & 0.8$^{+0.9}_{-0.6}$ & 0.1$^{+0.1}_{-0.1}$ & 0.3$^{+0.3}_{-0.3}$ & 0.0$^{+0.0}_{-0.0}$ & 0.0$^{+0.0}_{-0.0}$ & 0.0$^{+0.0}_{-0.0}$ & 0.0$^{+0.0}_{-0.0}$ \\
    \midrule
    GR00T N1.6 & 2 frames & 7 & 50.5$^{+7.6}_{-7.3}$ & 68.8$^{+5.5}_{-5.4}$ & 28.6$^{+7.6}_{-7.1}$ & 33.5$^{+4.7}_{-4.7}$ & 18.8$^{+8.4}_{-7.6}$ & 62.8$^{+12.7}_{-13.4}$ & 1.5$^{+1.4}_{-1.2}$ & 1.7$^{+2.8}_{-1.7}$ & 0.0$^{+0.0}_{-0.0}$ & 8.8$^{+6.7}_{-6.2}$ \\
    OpenVLA-OFT & 2 frames & 6\rlap{$^{\ddagger}$} & 23.2$^{+7.2}_{-6.9}$ & 56.4$^{+7.1}_{-6.7}$ & 4.0$^{+3.2}_{-2.8}$\rlap{$^{\dagger}$} & 22.9$^{+12.1}_{-11.5}$\rlap{$^{\dagger}$} & 24.2$^{+9.9}_{-9.4}$ & 23.7$^{+9.9}_{-9.4}$ & 0.7$^{+1.4}_{-0.7}$ & 1.1$^{+1.7}_{-1.1}$ & 0.8$^{+1.7}_{-0.8}$ & 9.2$^{+10.0}_{-8.3}$ \\
    $\pi_{0.5}$ & 2 frames & 3 & 92.1$^{+2.6}_{-3.0}$ & 91.7$^{+2.6}_{-2.7}$ & 67.0$^{+8.3}_{-8.4}$ & 46.0$^{+6.5}_{-7.2}$ & 66.2$^{+11.5}_{-12.5}$ & 77.8$^{+9.1}_{-11.1}$ & 34.5$^{+12.6}_{-11.8}$ & 34.2$^{+16.5}_{-15.1}$ & 37.9$^{+16.7}_{-15.4}$ & 46.2$^{+16.2}_{-18.8}$ \\
    \midrule
    DynamicVLA & 2 frames & 3 & 94.2$^{+1.3}_{-1.4}$ & 92.2$^{+2.6}_{-3.0}$ & 62.0$^{+5.9}_{-5.5}$ & 46.0$^{+7.6}_{-7.4}$ & 70.6$^{+11.8}_{-13.6}$ & 84.7$^{+7.2}_{-8.7}$ & 39.2$^{+16.1}_{-16.7}$ & 11.9$^{+8.1}_{-7.3}$ & 22.5$^{+12.1}_{-12.9}$ & 32.1$^{+10.8}_{-10.8}$ \\
    PUMA$^{\S}$ & 5-frame flow & 5\rlap{$^{\ddagger}$} & 72.3$^{+6.4}_{-6.8}$ & 85.5$^{+3.3}_{-3.6}$ & 48.6$^{+15.6}_{-15.8}$ & 62.6$^{+9.2}_{-9.0}$ & 47.7$^{+11.9}_{-12.1}$ & 65.9$^{+9.7}_{-10.3}$ & 8.2$^{+6.1}_{-5.0}$ & 1.8$^{+1.9}_{-1.8}$ & 13.3$^{+10.0}_{-9.2}$ & 15.0$^{+5.8}_{-6.7}$ \\
    \midrule
    $\pi_{\Delta}$ (ours) & 3 frames as $\Delta I_{2,8}$ & 2 & 97.5$^{+1.0}_{-1.2}$ & 94.3$^{+3.0}_{-3.4}$ & 89.3$^{+5.1}_{-5.7}$ & 67.2$^{+6.6}_{-7.4}$ & 74.6$^{+13.0}_{-13.8}$ & 85.9$^{+7.8}_{-9.6}$ & 57.8$^{+17.6}_{-19.4}$ & 64.5$^{+16.4}_{-17.8}$ & 52.5$^{+19.2}_{-20.0}$ & 47.5$^{+11.7}_{-17.9}$ \\
    \quad + RTC & same inputs & 2 & 98.0$^{+0.8}_{-1.1}$ & 94.9$^{+2.5}_{-3.1}$ & 89.6$^{+5.1}_{-5.6}$ & 71.8$^{+6.2}_{-6.9}$ & 76.1$^{+11.8}_{-13.2}$ & 85.3$^{+8.8}_{-10.8}$ & 57.8$^{+16.0}_{-17.2}$ & 66.1$^{+16.2}_{-17.5}$ & 50.8$^{+17.1}_{-20.0}$ & 49.2$^{+15.0}_{-17.5}$ \\
    \bottomrule
  \end{tabular}
  \end{adjustbox}
\end{table*}

\begin{table*}
  \centering
  \caption{95\% bootstrap confidence intervals for Tab.~\ref{tab:recipe}(a), computed as in Tab.~\ref{tab:ci_main}.}
  \label{tab:ci_recipe}
  \small
  \setlength{\tabcolsep}{3pt}
  \begin{adjustbox}{max width=0.94\textwidth}
  \begin{tabular}{lrr rr >{\columncolor{black!7}}r>{\columncolor{black!7}}r rr >{\columncolor{black!7}}r>{\columncolor{black!7}}r >{\columncolor{black!7}}r>{\columncolor{black!7}}r}
    \toprule
    & & & \multicolumn{2}{c}{Belt} & \multicolumn{2}{c}{Extrap} & \multicolumn{2}{c}{Seq} & \multicolumn{2}{c}{Unseen depth} & \multicolumn{2}{c}{Pause} \\
    \cmidrule(lr){4-5} \cmidrule(lr){6-7} \cmidrule(lr){8-9} \cmidrule(lr){10-11} \cmidrule(lr){12-13}
    Inputs & $\ell$ & $k$ & \pick & \place & \pick & \place & \pick & \place & \pick & \place & \pick & \place \\
    \midrule
    $\Delta I_{2,8}$ ($\pi_{\Delta}$) & 69.9 & 2 & 97.5$^{+1.0}_{-1.2}$ & 94.3$^{+3.0}_{-3.4}$ & 89.3$^{+5.1}_{-5.7}$ & 67.2$^{+6.6}_{-7.4}$ & 74.6$^{+13.0}_{-13.8}$ & 85.9$^{+7.8}_{-9.6}$ & 57.8$^{+17.6}_{-19.4}$ & 64.5$^{+16.4}_{-17.8}$ & 52.5$^{+19.2}_{-20.0}$ & 47.5$^{+11.7}_{-17.9}$ \\
    two-frame & 101.0 & 3 & 92.1$^{+2.6}_{-3.0}$ & 91.7$^{+2.6}_{-2.7}$ & 67.0$^{+8.3}_{-8.4}$ & 46.0$^{+6.5}_{-7.2}$ & 66.2$^{+11.5}_{-12.5}$ & 77.8$^{+9.1}_{-11.1}$ & 34.5$^{+12.6}_{-11.8}$ & 34.2$^{+16.5}_{-15.1}$ & 37.9$^{+16.7}_{-15.4}$ & 46.2$^{+16.2}_{-18.8}$ \\
    \midrule
    $\Delta I_{2}$ & 68.3 & 2 & 98.1$^{+0.6}_{-0.7}$ & 94.4$^{+2.7}_{-3.1}$ & 81.9$^{+6.7}_{-6.5}$ & 54.9$^{+6.1}_{-6.5}$ & 72.5$^{+12.0}_{-12.8}$ & 80.1$^{+9.1}_{-10.5}$ & 49.8$^{+15.6}_{-14.7}$ & 46.2$^{+19.9}_{-19.5}$ & 37.9$^{+15.0}_{-15.4}$ & 52.1$^{+11.7}_{-14.6}$ \\
    $\Delta I_{2,16}$ & 69.3 & 2 & 98.4$^{+0.8}_{-0.9}$ & 94.0$^{+2.6}_{-2.9}$ & 91.8$^{+4.2}_{-4.7}$ & 59.7$^{+7.8}_{-8.7}$ & 73.0$^{+12.2}_{-13.2}$ & 78.5$^{+8.9}_{-10.4}$ & 53.6$^{+16.5}_{-16.8}$ & 54.4$^{+16.7}_{-16.5}$ & 45.0$^{+18.3}_{-20.4}$ & 36.2$^{+10.8}_{-12.9}$ \\
    $\Delta I_{2,16}$ + aux & 69.0 & 2 & 98.0$^{+0.9}_{-0.9}$ & 93.5$^{+2.9}_{-3.5}$ & 88.8$^{+4.7}_{-5.2}$ & 63.5$^{+6.9}_{-7.4}$ & 72.4$^{+12.0}_{-13.2}$ & 81.1$^{+7.8}_{-9.1}$ & 58.9$^{+18.7}_{-19.5}$ & 48.0$^{+19.2}_{-18.8}$ & 50.0$^{+20.0}_{-20.0}$ & 38.8$^{+11.7}_{-12.9}$ \\
    $\Delta I_{2,8,16}$ + aux & 80.3 & 3 & 97.4$^{+0.9}_{-1.1}$ & 93.7$^{+2.6}_{-2.9}$ & 85.4$^{+5.8}_{-6.7}$ & 64.4$^{+8.1}_{-8.5}$ & 75.9$^{+11.5}_{-12.7}$ & 84.1$^{+8.5}_{-10.2}$ & 56.9$^{+16.7}_{-17.6}$ & 51.1$^{+20.1}_{-19.6}$ & 43.3$^{+15.0}_{-17.5}$ & 41.2$^{+7.1}_{-8.8}$ \\
    \bottomrule
  \end{tabular}
  \end{adjustbox}
\end{table*}

\section{Additional Results for the Public VLAs}
\label{app:speedlat}

\begin{table}
  \centering
  \caption{Latency sensitivity by belt speed: six-model mean
  SR (\%, \pick and \place pooled) on the delay-sweep runs. Retention is the $k{=}8$ score as a fraction of
  $k{=}1$.}
  \label{tab:speedlat}
  \small
  \setlength{\tabcolsep}{4pt}
  \begin{adjustbox}{max width=0.94\columnwidth}
  \begin{tabular}{lrrrrrr}
    \toprule
    Speed (m/s) & $k{=}1$ & $k{=}2$ & $k{=}4$ & $k{=}6$ & $k{=}8$ & Retention \\
    \midrule
    0.05 & 32.2 & 34.8 & 33.3 & 28.2 & 19.9 & 62\% \\
    0.15 & 56.0 & 53.8 & 46.2 & 31.9 & 18.2 & 32\% \\
    0.25 & 34.4 & 33.4 & 28.1 & 16.0 & 6.0 & 17\% \\
    \bottomrule
  \end{tabular}\end{adjustbox}
\end{table}

\paragraph{Latency by belt speed.} The delay sweep of Sec.~\ref{sec:success-latency} pools six suites. Broken out by belt
speed (Tab.~\ref{tab:speedlat}), the latency penalty steepens with speed. We compare retention rather than absolute drops because the mid speed starts highest and has the most room to fall. Per model the
interaction is sharper. The GR00T models and RLDX lose nothing at 0.05\,m/s (their $k{=}8$ scores match or exceed $k{=}1$) but decline at the faster speeds, so a slow scene tolerates long action commitments that a fast scene punishes.

On the two seq suites the same sweep (one run per setting, noise seeds fixed) shows the same model-conditional pattern. VLANeXt leads at $k{=}1$ (52.1) and is last at $k{=}8$ (1.4). OpenVLA-OFT and $\pi_{0.5}$ lose 36.4 and 38.0 points from $k{=}1$ to $8$, the two GR00T models 8.0 and 11.0.

\paragraph{Chunk run-out at the deployment delay.} Four rows of Tab.~\ref{tab:main} are served past the point where the chunk runs
out ($2k > H$). Averaged over the ten training belt suites, the client holds the last action at the deployment delay for 39.2\% of the steps for OpenVLA-OFT ($k{=}5$), 65.4\% for its two-frame variant ($k{=}6$), 87.7\% for VLANeXt ($k{=}9$) and 38.7\% for PUMA ($k{=}5$). At $k{=}4$, where no chunk runs out, the six-suite belt means order the public models as OpenVLA-OFT 55.6, $\pi_{0.5}$ 40.6, RLDX 33.7, GR00T N1.6 28.8, GR00T N1.7 28.3 and VLANeXt 28.1. The first two match the order at their own delays, and the last four lie within 5.6 points of each other.

\paragraph{One frame versus two frames.} Figure~\ref{fig:onetwo} draws the one-frame and two-frame rows of
Tab.~\ref{tab:persuite} against belt speed for the three models trained in both configurations. On \place the one-frame rows of $\pi_{0.5}$ and GR00T N1.6 peak at the middle trained speed (70.7 and 47.6 at 0.15\,m/s) and fall at both ends (23.8 and 20.6 at 0.05\,m/s, 32.1 and 23.2 at 0.25\,m/s). The second frame removes the drop at 0.05\,m/s (96.5 and 80.1), where it gains most. On $\pi_{0.5}$ \pick, the gain is largest at 0.15\,m/s and similar at the two ends. Traced re-runs of the two $\pi_{0.5}$ rows (24 episodes per task, one noise seed; Figure~\ref{fig:onetwo}, bottom) show a systematic speed-dependent alignment error in the one-frame policy that the second frame largely removes (onset = the gripper width first starts to close within reach of the object on \pick, or to open after the first lift on \place). Measured along the belt, it closes its gripper 2.2\,cm ahead of the object at 0.05\,m/s and behind it from 0.20\,m/s on (medians; slope $-2.6$\,cm per 0.1\,m/s, 95\% CI $[-2.9, -2.3]$). On \place it releases the object 9.0\,cm ahead of the basket centre at 0.05\,m/s and 6.6\,cm behind it at 0.25\,m/s. The median grasp-onset offset of the two-frame policy stays within 0.4\,cm at every speed. GR00T N1.6 shows the same pattern more strongly. Its one-frame offset falls by 4.4\,cm per 0.1\,m/s on \pick and 13.3 on \place, against 1.2 and 4.7 for its two-frame row, although the two-frame row is served one delay bin later ($k{=}7$ against 6).
On OpenVLA-OFT \pick the two-frame variant scores lower from 0.10\,m/s on, consistent with the extra control step of charged latency it incurs ($k{=}5$ to $6$). 

\begin{figure*}
  \centering
  \includegraphics[width=\textwidth]{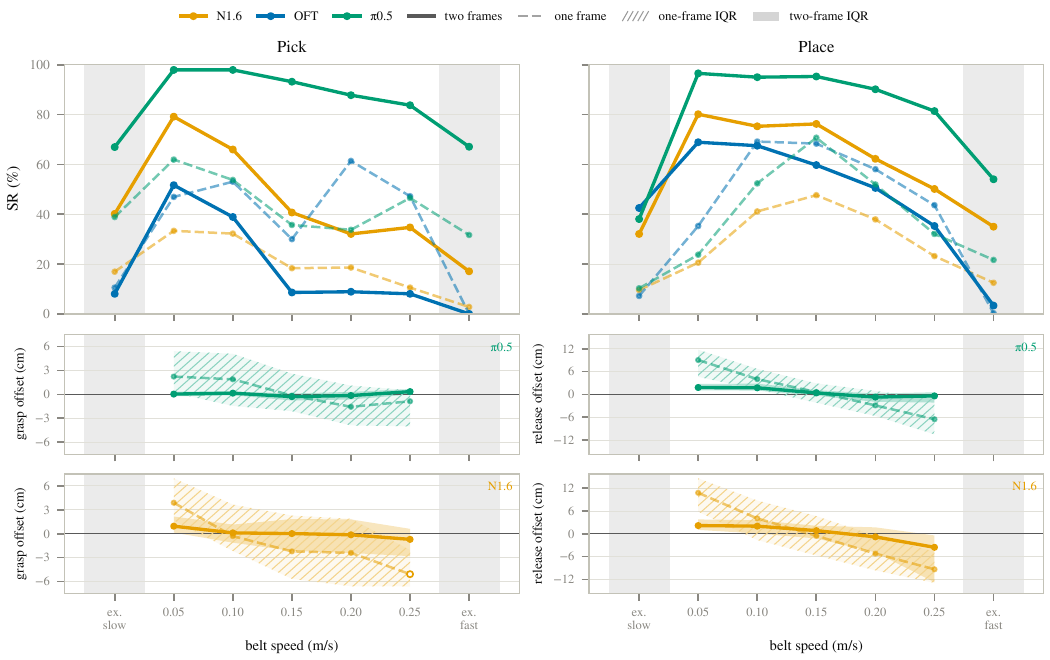}
  \caption{One frame (dashed) versus two frames (solid) across belt speed for the three models trained in both
  configurations; held-out bands shaded. Bottom: along-belt offset of the gripper from the object at grasp onset (\pick) and of the object from the basket centre at release (\place) in traced re-runs of the $\pi_{0.5}$ and GR00T N1.6 rows, one row per model, median and interquartile range (IQR, 25th to 75th percentile) band over the episodes with the event (59 to 100\% of them; open marker below 80\%); positive = ahead of the target.}
  \label{fig:onetwo}
\end{figure*}

\paragraph{PUMA with its world-model objective.} The PUMA row of Tab.~\ref{tab:main} is trained without the future-prediction
objective of its released recipe (App.~\ref{app:recipe}). We retrained it with that objective at its released settings. Four added world tokens predict the DINOv2~\cite{oquab2023dinov2} features of the base-view region that Grounded
SAM~2~\cite{ren2024grounded,ravi2024sam2} finds for the instruction. The targets lie 4, 8, 12 and 16 control steps ahead (0.16 to 0.64\,s), and the loss is a cosine
loss of weight 0.05. Data, 40k steps, batch, learning rate and seed match the PUMA row. A paired latency
probe against PUMA puts it at 167.4\,ms against 166.1\,ms, so both rows are served at $k{=}5$. On the trained \pick belts the world-model run scores 4.4 points higher (Tab.~\ref{tab:pumawm}).
The gain sits at the three faster speeds ($+4.2$, $+13.3$ and $+8.6$ at 0.15, 0.20 and 0.25\,m/s), while 0.05 and 0.10\,m/s lose
2.5 and 1.7. On the trained \place belts it scores 1.4 lower. On the other columns the differences range from $-5.0$ to $+2.5$. With one training and one evaluation run per row, we read only the gains at 0.20 and 0.25\,m/s, as a direction that more runs would have to confirm.

\begin{table}
  \centering
  \caption{OpenVLA-OFT normalization ablation (SR \%, native-input model, 60 episodes per task, charged $k{=}5$ at 162\,ms, deterministic decode). Own: each fixed-speed suite decoded with its own statistics, the Tab.~\ref{tab:main} protocol. 0.15\,m/s: all five suites decoded with the 0.15\,m/s suite's statistics, the convention of the random-speed suites. $\Delta$ is own minus 0.15\,m/s.}
  \label{tab:oftnorm}
  \small
  \setlength{\tabcolsep}{4pt}
  \begin{adjustbox}{max width=0.94\columnwidth}
  \begin{tabular}{l rrr rrr}
    \toprule
    & \multicolumn{3}{c}{\pick} & \multicolumn{3}{c}{\place} \\
    \cmidrule(lr){2-4} \cmidrule(lr){5-7}
    Belt (m/s) & own & 0.15\,m/s & $\Delta$ & own & 0.15\,m/s & $\Delta$ \\
    \midrule
    0.05 & 46.9 & 12.5 & +34.4 & 35.3 & 15.3 & +20.0 \\
    0.10 & 53.1 & 11.1 & +41.9 & 69.2 & 50.8 & +18.3 \\
    0.15 & 30.0 & 30.0 & +0.0 & 68.3 & 68.3 & +0.0 \\
    0.20 & 61.4 & 0.0 & +61.4 & 58.1 & 24.7 & +33.3 \\
    0.25 & 47.2 & 0.0 & +47.2 & 43.6 & 0.0 & +43.6 \\
    \midrule
    mean & 47.7 & 10.7 & +37.0 & 54.9 & 31.8 & +23.1 \\
    \bottomrule
  \end{tabular}\end{adjustbox}
\end{table}

\begin{table}
  \centering
  \caption{PUMA with the world-model objective against the PUMA row of Tab.~\ref{tab:main} (trained
  without it), success in \%, one training and one evaluation run per row; held-out columns shaded. Difference: world model minus PUMA.}
  \label{tab:pumawm}
  \small
  \setlength{\tabcolsep}{2.4pt}
  \begin{adjustbox}{max width=0.94\columnwidth}
  \begin{tabular}{l rr >{\columncolor{black!7}}r>{\columncolor{black!7}}r rr >{\columncolor{black!7}}r>{\columncolor{black!7}}r >{\columncolor{black!7}}r>{\columncolor{black!7}}r}
    \toprule
    & \multicolumn{2}{c}{Belt} & \multicolumn{2}{c}{Extrap} & \multicolumn{2}{c}{Seq} & \multicolumn{2}{c}{Unseen depth} & \multicolumn{2}{c}{Pause} \\
    \cmidrule(lr){2-3} \cmidrule(lr){4-5} \cmidrule(lr){6-7} \cmidrule(lr){8-9} \cmidrule(lr){10-11}
    & \pick & \place & \pick & \place & \pick & \place & \pick & \place & \pick & \place \\
    \midrule
    PUMA (Tab.~\ref{tab:main}) & 72.3 & 85.5 & 48.6 & 62.6 & 47.7 & 65.9 & 8.2 & 1.8 & 13.3 & 15.0 \\
    PUMA + world model & 76.7 & 84.1 & 44.6 & 61.5 & 47.4 & 68.1 & 4.6 & 3.5 & 8.3 & 17.5 \\
    difference & $+4.4$ & $-1.4$ & $-4.0$ & $-1.1$ & $-0.3$ & $+2.2$ & $-3.6$ & $+1.7$ & $-5.0$ & $+2.5$ \\
    \bottomrule
  \end{tabular}\end{adjustbox}
\end{table}

\paragraph{Normalization-key ablation for OpenVLA-OFT.}
OpenVLA-OFT normalizes its proprioceptive input and un-normalizes its action output with
per-dataset statistics. The mixture checkpoint stores one entry per trained suite, and the server selects the entry named after the evaluated suite. The model thus receives the belt speed through the statistics, an input no other model gets. The random-speed
suites have no entry of their own and use the 0.15\,m/s suite's statistics. Table~\ref{tab:oftnorm}
decodes the five fixed-speed suites with those statistics. The model loses at all four other speeds on both families, and the 0.15\,m/s row is unchanged because the decode is deterministic.

\section{World-Model Policies}
\label{app:wam}
\begin{table*}
  \centering
  \caption{World-model policies on the columns of Tab.~\ref{tab:main} (SR \%), each at its own measured latency $\ell$
  (delay index $k$). Mean = ten-column mean. The last two rows are the rows of Tab.~\ref{tab:main} for the two-frame $\pi_{0.5}$ and for $\pi_{\Delta}$; held-out columns shaded.
  $^{\ddagger}$the chunk runs out at the deployment delay ($2k > H$).}
  \label{tab:wam}
  \small
  \setlength{\tabcolsep}{3pt}
  \begin{adjustbox}{max width=0.94\textwidth}
  \begin{tabular}{lrr rr >{\columncolor{black!7}}r>{\columncolor{black!7}}r rr >{\columncolor{black!7}}r>{\columncolor{black!7}}r >{\columncolor{black!7}}r>{\columncolor{black!7}}r r}
    \toprule
    & & & \multicolumn{2}{c}{Belt} & \multicolumn{2}{c}{Extrap} & \multicolumn{2}{c}{Seq} & \multicolumn{2}{c}{Unseen depth} & \multicolumn{2}{c}{Pause} & \\
    \cmidrule(lr){4-5} \cmidrule(lr){6-7} \cmidrule(lr){8-9} \cmidrule(lr){10-11} \cmidrule(lr){12-13}
    Model & $\ell$ (ms) & $k$ & \pick & \place & \pick & \place & \pick & \place & \pick & \place & \pick & \place & Mean \\
    \midrule
    VLA-JEPA & 217.4 & 6\rlap{$^{\ddagger}$} & 17.6 & 11.8 & 8.3 & 0.8 & 14.1 & 6.5 & 0.0 & 0.0 & 0.0 & 0.4 & 5.9 \\
    Fast-WAM & 112.1 & 3 & 40.8 & 36.9 & 12.4 & 3.2 & 53.3 & 51.5 & 12.4 & 22.4 & 14.6 & 26.2 & 27.4 \\
    LaWAM & 336.9 & 9\rlap{$^{\ddagger}$} & 9.1 & 6.0 & 7.5 & 1.8 & 3.0 & 2.0 & 0.0 & 0.0 & 0.0 & 0.0 & 2.9 \\
    SANA-Robot & 150.7 & 4 & 93.6 & 90.8 & 87.6 & 74.7 & 81.3 & 85.6 & 58.1 & 69.8 & 41.2 & 41.2 & 72.4 \\
    \midrule
    Two-frame $\pi_{0.5}$ & 101.0 & 3 & 92.1 & 91.7 & 67.0 & 46.0 & 66.2 & 77.8 & 34.5 & 34.2 & 37.9 & 46.2 & 59.4 \\
    $\pi_{\Delta}$ (ours) & 69.9 & 2 & 97.5 & 94.3 & 89.3 & 67.2 & 74.6 & 85.9 & 57.8 & 64.5 & 52.5 & 47.5 & 73.1 \\
    \bottomrule
  \end{tabular}\end{adjustbox}
\end{table*}

We also evaluate four world-model policies on the cells of Tab.~\ref{tab:main}. VLA-JEPA~\cite{sun2026vlajepa} is a VLA
with a latent world model. Fast-WAM~\cite{yuan2026fastwam}, LaWAM~\cite{chen2026lawam} and SANA-Robot~\cite{zhao2026sanarobot}
are world action models, which learn future scene dynamics together with the actions. Each is finetuned on the twelve training
suites of Sec.~\ref{sec:benchmark}. The evaluated checkpoints are at step 40{,}000, Fast-WAM's at step 78{,}580 (10 epochs of its recipe).

Each model runs as an asynchronous server under the rule of Sec.~\ref{sec:protocol}. Its latency $\ell$ is the
charge of the one-frame $\pi_{0.5}$ (92.0\,ms) plus the mean difference in median latency to that server, measured in pairs
on two belt suites. A pre-registered rule takes the median of three probe rounds only when the first lands within 5\,ms of a
bin edge of $k$. Every charge lies at least 7.9\,ms from the nearest edge, so one round sets it.
Fast-WAM is compiled and uses 10 function evaluations. LaWAM runs as built with 10 flow steps. SANA-Robot runs its
optimized bfloat16 path with 2 function evaluations. VLA-JEPA and LaWAM return chunks of 7 and 10 actions, which run out at
their delays. Fast-WAM and SANA-Robot return 32. SANA-Robot predicts absolute end-effector poses, and the client turns each
executed row into the benchmark's delta command from the current end-effector pose. Its episode memory needs requests on a fixed
grid whose period divides its 32-action chunk. At its $k{=}4$ the protocol's update period is four control steps. Four divides
32, so its cells follow the protocol unchanged.

SANA-Robot is the only world-model policy close to \pid (Tab.~\ref{tab:wam}). Its ten-column mean is 72.4,
against 73.1 for \pid. It is higher on four columns: Extrap \place ($+7.5$), Seq \pick ($+6.7$) and Unseen depth in both
families ($+0.3$ \pick, $+5.3$ \place). \pid is higher on the other six, most on Pause (11.3 points on \pick and
6.3 on \place). Fast-WAM has a mean of 27.4, VLA-JEPA 5.9 and LaWAM 2.9. These three are below the two-frame $\pi_{0.5}$ on
every column.

Part of the deficit of VLA-JEPA and LaWAM is latency. Served at $k{=}1$ on six belt suites (\pick and \place at 0.05,
0.15 and 0.25\,m/s, one seed), VLA-JEPA gains 45.9 points on \pick and 25.7 on \place over its charged cells. LaWAM gains
23.7 and 29.0, and Fast-WAM 7.7 and 1.5. Each row comes from one finetuning run, and each charge from one probe round.

\begin{figure*}[t]
  \centering
  \includegraphics[width=0.84\textwidth]{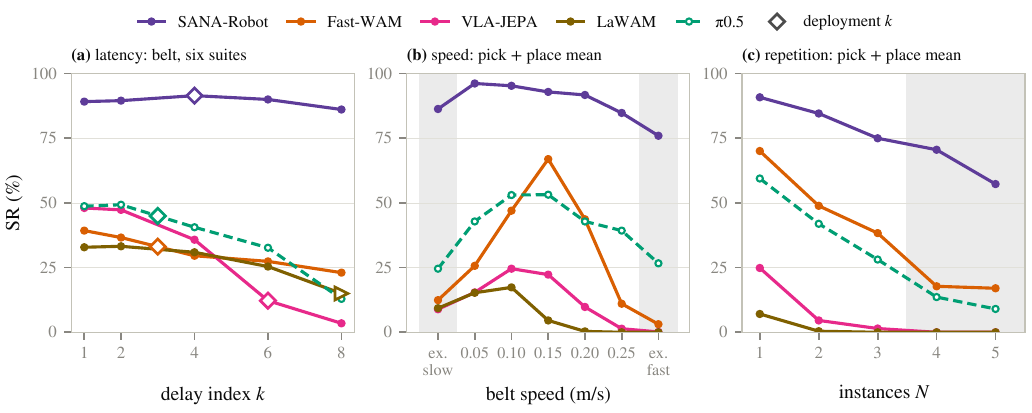}
  \caption{The four world-model policies on the three axes, with the one-frame $\pi_{0.5}$
  dashed; \pick and \place averaged in (b, c). (a) Belt success versus the delay index $k$, one run per cell;
  diamonds mark the deployment $k$, LaWAM's $k{=}9$ drawn as a triangle at $k{=}8$. (b) Success versus belt speed, held-out
  ends shaded. (c) Success versus the number of instances $N$; $N = 4, 5$ are unseen.}
  \label{fig:wamk}
\end{figure*}

Fig.~\ref{fig:wamk} sweeps $k$ on the same six suites. SANA-Robot keeps 86.1 at $k{=}8$ against 89.2 at $k{=}1$,
and Fast-WAM falls from 39.3 to 23.1; both return 32 actions. The shorter chunks of VLA-JEPA and LaWAM run out once
$2k > H$, and both drop faster from there: VLA-JEPA from 47.3 at $k{=}2$ to 3.5 at $k{=}8$, LaWAM from 30.9 at $k{=}4$
to 15.0 at $k{=}8$. On the speed and repetition axes (Fig.~\ref{fig:wamk}b, c), SANA-Robot is the highest curve at
every point. Fast-WAM peaks at 0.15\,m/s (66.9) and falls to 11.0 at 0.25\,m/s.

\section{Recipe Details}
\label{app:recipe}

\paragraph{Recipe deviations.} Each model trains with its
released finetuning recipe; we deviate only where the twelve-suite
mixture or our cluster required it. Every trainer samples frames in proportion to suite size (the share column of
Tab.~\ref{tab:data}), except VLANeXt, which samples the twelve suites uniformly. GR00T N1.6 and N1.7 extend the
released 20k-step budget to 40k; N1.7 keeps the released 640
global batch and N1.6 the released 256 (four GPUs, two accumulation steps). OpenVLA-OFT runs 16 GPUs at per-GPU batch 2, a global batch of 32 instead of the released 64 (8 per GPU on the released 8-GPU recipe). $\pi_{0.5}$ extends 30k steps to 40k; its two-frame variant and \pid halve the batch to 128 to fit the added image tokens. VLANeXt extends 10k steps to 40k and disables the released auxiliary DCT loss term.
RLDX trains with the settings of its released benchmark scripts for 40k steps instead of 60k and keeps its native four-frame video window (length 4, stride 2). DynamicVLA keeps the released
global batch of 352 (four GPUs at 11 per GPU with eight-step
gradient accumulation, instead of the released eight GPUs at 44) and
trains for 14 epochs. It cannot start from the public base weights,
whose vision-tower layer scales are near zero without the authors'
unreleased pretraining stage. It therefore warm-starts from the released LIBERO checkpoint. PUMA is finetuned in full from the Qwen3-VL-4B-Instruct-Action weights its released recipe starts from, with its five-frame flow input and with the recipe's future-prediction (world-model) objective disabled. We also trained PUMA with the objective enabled
(Tab.~\ref{tab:pumawm}).

\paragraph{Recipe details for the $\pi_{0.5}$ line.} Color jitter is disabled on the two difference slots. The base view and both difference slots share one random crop and rotation, so each difference image agrees with its raw frame; the wrist view is not geometrically augmented. The optimizer follows the released $\pi_{0.5}$ LIBERO recipe: a
10k-step warm-up to a learning rate of $5\times10^{-5}$ held thereafter, AdamW with gradient
clipping at 1.0, and an exponential moving average of the weights with decay 0.999.

\begin{figure}
  \centering
  \includegraphics[width=\columnwidth]{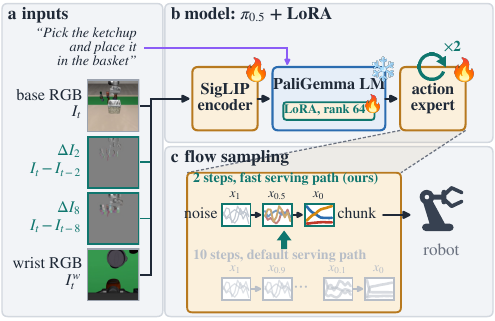}
  \caption{\pid at a glance. (a) The four image inputs at time $t$: base view,
  $\Delta I_2$, $\Delta I_8$, and wrist view, with the prompt. (b) $\pi_{0.5}$ with the
  image encoder and action expert trained and the language model frozen behind rank-64 adapters.
  (c) Inside the action expert, two Euler steps on the fast serving path turn noise into the action chunk instead of the ten-step default.}
  \label{fig:system}
\end{figure}

\paragraph{Finetuning capacity.} Table~\ref{tab:ladder} is the rank sweep behind the
rank-64 choice of Sec.~\ref{sec:recipe-train}, measured on the two-frame $\pi_{0.5}$ variant with
the same data, step budget, batch and schedule, two noise seeds per row and each row at its
own latency (the frozen row is served on the full variant's graph and charged its latency). All rows sit at $k{=}3$ (100.4 to 105.2\,ms), so they compare at the same delay. With the SigLIP tower and the language model frozen, the belt collapses (14.6 \pick,
28.5 \place). Rank-16 adapters on the language model (scale $\alpha/r = 1$ at every rank) recover \place (82.0) but not \pick (44.4);
rank 64 recovers both (86.0 and 89.8), and the full update adds $+6.1$ and $+1.9$ on top.
The lower block repeats the comparison on the single-window $\Delta I_2$ variant at ten sampling steps and the same delay, where rank 64 is $+3.1$ \pick and $-1.1$ \place against the full update.
\begin{table}
  \centering
  \caption{Rank sweep on the two-frame $\pi_{0.5}$ variant (belt SR \%, five-speed means over two noise seeds, each row at its own latency, all $k{=}3$). Frozen = SigLIP tower and language model frozen, action expert trained; LoRA rows = rank-16 or rank-64 adapters on the language model, tower and action expert trained in full. Bottom: the single-window $\Delta I_2$ variant (the current scene and wrist frames, with $\Delta I_2$ in place of the past scene frame; the recipe adds $\Delta I_8$), full update versus rank 64, ten sampling steps.}
  \label{tab:ladder}
  \small
  \setlength{\tabcolsep}{4pt}
  \begin{adjustbox}{max width=0.94\columnwidth}
  \begin{tabular}{@{}lrrr@{}}
    \toprule
    Trainable set & $\ell$ & \pick & \place \\
    \midrule
    Backbone frozen (action expert only) & 101.0 & 14.6 & 28.5 \\
    LoRA rank 16 (SigLIP, expert full) & 104.0 & 44.4 & 82.0 \\
    LoRA rank 64 (SigLIP, expert full) & 104.3 & 86.0 & 89.8 \\
    Full finetune & 101.0 & 92.1 & 91.7 \\
    \midrule
    $\Delta I_2$, full finetune & 100.4 & 92.9 & 92.8 \\
    $\Delta I_2$, LoRA rank 64 & 105.2 & 96.0 & 91.7 \\
    \bottomrule
  \end{tabular}\end{adjustbox}
\end{table}

\begin{table*}
  \centering
  \caption{The two-frame $\pi_{0.5}$ and \pid, each under both servings (SR \%). Columns as in
  Tab.~\ref{tab:main}; Steps = sampling steps, Path = serving path, $\ell$ = charged latency in ms, Mean = mean of the ten columns.}
  \label{tab:serving2f}
  \footnotesize
  \setlength{\tabcolsep}{4pt}
  \begin{tabular}{lrlrr rr >{\columncolor{black!7}}r>{\columncolor{black!7}}r rr >{\columncolor{black!7}}r>{\columncolor{black!7}}r >{\columncolor{black!7}}r>{\columncolor{black!7}}r r}
    \toprule
    & & & & & \multicolumn{2}{c}{Belt} & \multicolumn{2}{c}{Extrap} & \multicolumn{2}{c}{Seq} & \multicolumn{2}{c}{Unseen depth} & \multicolumn{2}{c}{Pause} & \\
    \cmidrule(lr){6-7} \cmidrule(lr){8-9} \cmidrule(lr){10-11} \cmidrule(lr){12-13} \cmidrule(lr){14-15}
    Model & Steps & Path & $\ell$ & $k$ & \pick & \place & \pick & \place & \pick & \place & \pick & \place & \pick & \place & Mean \\
    \midrule
    $\pi_{0.5}$, 2 frames & 10 & default & 101.0 & 3 & 92.1 & 91.7 & 67.0 & 46.0 & 66.2 & 77.8 & 34.5 & 34.2 & 37.9 & 46.2 & 59.4 \\
    $\pi_{0.5}$, 2 frames & 2 & fast & 59.5 & 2 & 95.0 & 93.8 & 77.4 & 49.6 & 71.6 & 80.9 & 43.6 & 53.9 & 41.2 & 45.4 & 65.3 \\
    \addlinespace
    \pid & 10 & default & 106.9 & 3 & 94.6 & 93.6 & 83.3 & 64.2 & 73.7 & 81.4 & 48.7 & 53.8 & 39.2 & 42.1 & 67.4 \\
    \pid & 2 & fast & 69.9 & 2 & 97.5 & 94.3 & 89.3 & 67.2 & 74.6 & 85.9 & 57.8 & 64.5 & 52.5 & 47.5 & 73.1 \\
    \bottomrule
  \end{tabular}
\end{table*}

\paragraph{Serving against checkpoint.} In Tab.~\ref{tab:main}, \pid and the two-frame $\pi_{0.5}$ differ in two ways. One is
the checkpoint, which differs in its inputs and in its adaptation (rank-64 adapters on the language model for \pid, a full finetune for the two-frame model). The other is the serving: \pid runs two sampling steps on the fast path ($k{=}2$), the two-frame model ten on the default path ($k{=}3$).
Tab.~\ref{tab:serving2f} crosses the two, with each checkpoint served
both ways at its own charged latency and two noise seeds per cell. The fast serving raises the ten-column mean of the two-frame
checkpoint from 59.4 to 65.3 and that of \pid from 67.4 to 73.1. Moving from the two-frame checkpoint to \pid raises the mean from
59.4 to 67.4 under the default serving and from 65.3 to 73.1 under the fast one. The interaction of the two is $-0.2$ points in the
two-seed mean. On single noise seeds the serving effect ranges from 4.9 to 6.7 points and the checkpoint effect from 7.1 to 8.9.
Of the 13.7 points between the ten-column means of \pid and the two-frame $\pi_{0.5}$ in Tab.~\ref{tab:main}, the serving accounts for 41 to 43\% and the
checkpoint for 57 to 59\%, depending on which change is applied first. Under the fast serving \pid is above the two-frame checkpoint in each of the ten
columns of the two-seed mean, by 0.5 to 17.6 points. Under the default serving it is above in nine columns and 4.2 points below on
\place under the pause. Both gains are larger on the six held-out columns (shaded) than on the four trained ones: the serving gain 7.5 against 3.4 points for the two-frame checkpoint and 7.9 against 2.3 for \pid, the checkpoint gain 10.9 against 3.9 under the default serving and 11.3 against 2.7 under the fast one. 

\paragraph{Second training seed.} We train \pid and the two-frame $\pi_{0.5}$ a second time with a different training seed and the same data and configuration, and evaluate the new runs on the cells of Tab.~\ref{tab:main} under the same serving and noise seeds (Tab.~\ref{tab:seed2}). Differences between the two runs of a model include the evaluation's own run-to-run variation
(App.~\ref{app:repro}, Seeding). In the second runs \pid is above the two-frame model in each of the ten columns, by 2.1
to 32.8 points, against 1.2 to 30.3 in the runs of Tab.~\ref{tab:main}. The ten-column means of the second runs are 71.8 for \pid and 57.1 for the two-frame model, a gap of 14.7 points against 13.7 in Tab.~\ref{tab:main}. Per column the
two runs of a model differ by at most 5.0 points for \pid and 7.1 for the two-frame model, both on \pick under the pause.

\begin{table*}
  \centering
  \caption{Two training runs of \pid and of the two-frame $\pi_{0.5}$ (run 1 is the run of Tab.~\ref{tab:main}), success in \%,
  each value the mean of two noise seeds. Gap: \pid minus the two-frame model within a run.}
  \label{tab:seed2}
  \small
  \setlength{\tabcolsep}{2.4pt}
  \begin{adjustbox}{max width=0.94\textwidth}
  \begin{tabular}{lrrrrrrrrrr}
    \toprule
    & \multicolumn{2}{c}{Belt} & \multicolumn{2}{c}{Extrap} & \multicolumn{2}{c}{Seq} & \multicolumn{2}{c}{Unseen depth} & \multicolumn{2}{c}{Pause} \\
    \cmidrule(lr){2-3} \cmidrule(lr){4-5} \cmidrule(lr){6-7} \cmidrule(lr){8-9} \cmidrule(lr){10-11}
    & \pick & \place & \pick & \place & \pick & \place & \pick & \place & \pick & \place \\
    \midrule
    \pid, run 1 & 97.5 & 94.3 & 89.3 & 67.2 & 74.6 & 85.9 & 57.8 & 64.5 & 52.5 & 47.5 \\
    \pid, run 2 & 98.2 & 95.2 & 91.7 & 62.4 & 73.8 & 83.3 & 58.9 & 62.5 & 47.5 & 44.6 \\
    two-frame $\pi_{0.5}$, run 1 & 92.1 & 91.7 & 67.0 & 46.0 & 66.2 & 77.8 & 34.5 & 34.2 & 37.9 & 46.2 \\
    two-frame $\pi_{0.5}$, run 2 & 91.8 & 92.8 & 68.2 & 48.2 & 61.7 & 71.6 & 34.0 & 29.7 & 30.8 & 42.5 \\
    \midrule
    gap, run 1 & $+5.4$ & $+2.7$ & $+22.3$ & $+21.2$ & $+8.4$ & $+8.1$ & $+23.3$ & $+30.3$ & $+14.6$ & $+1.2$ \\
    gap, run 2 & $+6.5$ & $+2.4$ & $+23.5$ & $+14.2$ & $+12.2$ & $+11.7$ & $+24.9$ & $+32.8$ & $+16.7$ & $+2.1$ \\
    \bottomrule
  \end{tabular}\end{adjustbox}
\end{table*}

\paragraph{Real-time chunking.} The + RTC rows of Tabs.~\ref{tab:main} and~\ref{tab:recipe}b
serve \pid with RTC guided inpainting~\cite{black2025rtc}. The guidance ($\beta{=}2$) pulls each new chunk toward the time-aligned remainder of the previous one: the first two actions get full weight and the following overlapping actions a decaying weight. Under the chunk-installation rule (App.~\ref{app:repro}) the first executed action of a chunk at $k{=}2$ is its third, so the fully weighted prefix covers actions the previous chunk already executed, while the executed actions remain under the decaying soft guidance. The held-out \place gain (71.8 against 67.2) holds on both noise seeds (spreads 1.7 and 0.8), while the unseen-depth \place gain (66.1 against 64.5) comes from one seed (69.3 and 62.9 against 61.9 and 67.1).

\paragraph{Recipe choices without the held-out columns.} Sec.~\ref{sec:ablations} states that the input window was chosen on
held-out suites. Table~\ref{tab:reselect} repeats that choice, the serving choice and the trainable-set choice on the interp
diagnostic suite, which draws each episode's speed between the trained ones and is not a column of Tab.~\ref{tab:main}. The rule is
the highest success count over the 1{,}440 episodes of a candidate (\pick and \place, two noise seeds). It was fixed when interp
results had been seen for five of the fifteen candidates. These are \pid, its RTC variant, the ten-step serving and the two full
finetunes of Tab.~\ref{tab:ladder}, the $\Delta I_2$ one only in an earlier evaluation.

The rule does not return \pid for the window or for the serving. Among the five windows it selects $\Delta I_{2,16}$ (96.7),
and \pid ranks fourth (94.8). Among the five servings it selects the RTC variant that Tab.~\ref{tab:main} lists as a separate row
(96.5 against 94.8 for \pid, again fourth).  For the
trainable set the result is split. On the two-frame sweep, which Sec.~\ref{sec:recipe-train} cites for the rank, it selects the full
finetune (90.7 against 89.2 for rank 64). On the $\Delta I_2$ pair it selects the rank-64 adapters (93.1 against 91.9), although one of
the two noise seeds alone prefers the full finetune (92.9 against 92.8). The suite separates the window and serving candidates little. The
five windows lie within 2.2 points of each other and the five servings within 2.6, while the two noise seeds of \pid alone give
95.4 and 94.2. Every window candidate still leads the other eleven models of Tab.~\ref{tab:main} in 7 to 10 of its ten columns (Tab.~\ref{tab:reselect}, right).

The right columns of the table show what the window choice changes in Tab.~\ref{tab:main}. All five window candidates have a
higher ten-column mean than each of the eleven other models, by 7.4 to 13.7 points over the two-frame $\pi_{0.5}$, the best of
them. The window selected on interp reaches 68.5 against 73.1 for \pid and leads the other models on seven of the ten columns, against all ten for \pid.  The first rank on the ten-column mean therefore does not depend on the window, while the size of the
lead and the lead on all ten columns do.
\begin{table}
  \centering
  \caption{Recipe choices re-made on the interp suite (speeds between the trained ones; SR \%, two noise seeds).
  Mean = mean of \pick and \place; bold = highest Mean per group. Two-frame = reference on the default path. Right, rows of (a):
  ten-column mean in Tab.~\ref{tab:main} and the number of its columns in which the candidate leads the other eleven models.
  $\ell$, $k$ as in Tab.~\ref{tab:recipe}. $^{\ast}$Charged at the two-step fast-path $\ell$.}
  \label{tab:reselect}
  \small
  \setlength{\tabcolsep}{4pt}
  \begin{adjustbox}{max width=0.94\columnwidth}
  \begin{tabular}{@{}lrrrrrrr@{}}
    \toprule
    & & & \multicolumn{3}{c}{Interp} & \multicolumn{2}{c}{Tab.~\ref{tab:main}} \\
    \cmidrule(lr){4-6} \cmidrule(l){7-8}
    Candidate & $\ell$ & $k$ & \pick & \place & Mean & Mean & Led \\
    \midrule
    \multicolumn{8}{@{}l}{\emph{(a) Input window}} \\
    $\Delta I_{2,8}$ ($\pi_{\Delta}$) & 69.9 & 2 & 96.5 & 93.1 & 94.8 & 73.1 & 10 \\
    $\Delta I_{2}$ & 68.3 & 2 & 98.3 & 94.4 & 96.4 & 66.8 & 7 \\
    $\Delta I_{2,16}$ & 69.3 & 2 & 97.9 & 95.4 & \textbf{96.7} & 68.5 & 7 \\
    $\Delta I_{2,16}$ + aux & 69.0 & 2 & 97.9 & 93.1 & 95.5 & 69.3 & 8 \\
    $\Delta I_{2,8,16}$ + aux & 80.3 & 3 & 96.8 & 92.1 & 94.4 & 69.4 & 8 \\
    two-frame (reference) & 101.0 & 3 & 91.2 & 90.1 & 90.7 & 59.4 & -- \\
    \midrule
    \multicolumn{8}{@{}l}{\emph{(b) Sampling steps, serving path}} \\
    10, default & 106.9 & 3 & 95.6 & 92.1 & 93.8 & & \\
    2, default & 96.0 & 3 & 96.1 & 94.3 & 95.2 & & \\
    2, fast ($\pi_{\Delta}$) & 69.9 & 2 & 96.5 & 93.1 & 94.8 & & \\
    2, fast + RTC & 77.2 & 2 & 97.6 & 95.3 & \textbf{96.5} & & \\
    1, fast$^{\ast}$ & 69.9 & 2 & 95.6 & 94.6 & 95.1 & & \\
    \midrule
    \multicolumn{8}{@{}l}{\emph{(c) Trainable set, two-frame input}} \\
    Backbone frozen (action expert only) & 101.0 & 3 & 16.5 & 30.3 & 23.4 & & \\
    LoRA rank 16 (SigLIP, expert full) & 104.0 & 3 & 43.8 & 86.0 & 64.9 & & \\
    LoRA rank 64 (SigLIP, expert full) & 104.3 & 3 & 86.9 & 91.5 & 89.2 & & \\
    Full finetune & 101.0 & 3 & 91.2 & 90.1 & \textbf{90.7} & & \\
    \addlinespace
    \multicolumn{8}{@{}l}{\emph{(d) Trainable set, $\Delta I_2$ input}} \\
    $\Delta I_2$, full finetune & 100.4 & 3 & 92.5 & 91.2 & 91.9 & & \\
    $\Delta I_2$, LoRA rank 64 (as in \pid) & 105.2 & 3 & 95.7 & 90.4 & \textbf{93.1} & & \\
    \bottomrule
  \end{tabular}\end{adjustbox}
\end{table}

\section{The Differenced-Image Channel on GR00T N1.6}
\label{sec:method}

The difference channel was first developed on GR00T N1.6. This appendix reports two things: $\Delta I$ also helps a second model, so its gain is not specific to $\pi_{0.5}$, and several input variants were tested only on GR00T N1.6 and not carried to $\pi_{0.5}$. Every variant
here follows the finetuning setup of Sec.~\ref{sec:sixmodel}, is evaluated under the paper's protocol, and is charged per-variant latency
(App.~\ref{app:repro}). 

\begin{table}
  \centering
  \caption{Temporal visual and motion inputs on GR00T N1.6 (SR \%; belt and seq averaged over two noise seeds per row, each variant at its own latency; every row but the $\Delta I$-only row keeps the raw current frames, the trace row with its tracks drawn onto them).}
  \label{tab:inputs}
  \small
  \setlength{\tabcolsep}{3.4pt}
  \begin{adjustbox}{max width=0.94\columnwidth}
  \begin{tabular}{lrrrr}
    \toprule
    & \multicolumn{2}{c}{Belt} & \multicolumn{2}{c}{Seq} \\
    \cmidrule(lr){2-3} \cmidrule(lr){4-5}
    Input configuration & \textsc{pick} & \textsc{place} & \textsc{pick} & \textsc{place} \\
    \midrule
    One frame (Tab.~\ref{tab:main} baseline) & 22.6 & 34.1 & 22.2 & 44.4 \\
    Two frames & 50.5 & 68.8 & 18.8 & 62.8 \\
    $\Delta I$ (current frame + its difference) & 65.9 & 80.2 & 25.4 & 61.9 \\
    \midrule
    Optical flow (RAFT) & 47.9 & 70.4 & 18.7 & 52.3 \\
    Belt velocity as state (flow-derived) & 24.2 & 26.0 & 13.3 & 37.1 \\
    $\Delta I$ only (no raw frames) & 48.7 & 82.0 & 19.4 & 63.6 \\
    Point tracks as state (CoTracker) & 13.9 & 22.6 & 2.2 & 6.8 \\
    Point traces drawn on the frame (TraceVLA-style~\cite{zheng2024tracevla}) & 5.6 & 8.4 & 0.2 & 2.7 \\
    \bottomrule
  \end{tabular}\end{adjustbox}
\end{table}

\subsection{The difference channel on a second model}
\label{sec:deltaI}

$\Delta I$ supplies the current frame together with the pixelwise difference of the two-frame
pair, dropping the older raw frame, at almost no serve-time cost (measured 249\,ms against
248 for plain two-frame). Explicit motion pays on top of the raw second frame of Sec.~\ref{sec:twoframe}, adding $+15.3$ and $+11.4$ on the belt families and $+6.7$ on \pick seq (two noise seeds per row, Tab.~\ref{tab:inputs}). $\Delta I$ without the raw frames drops \pick to 48.7 against 65.9 for the full channel while holding \place at 82.0 against 80.2, so on \pick the difference channel needs the raw frame beside it.

\subsection{Motion inputs tested only on GR00T N1.6}
\label{sec:motioninputs}

$\Delta I$ beats the heavier motion representations of Tab.~\ref{tab:inputs}.
A RAFT~\cite{teed2020raft} optical-flow channel, whose serve-time network raises the served latency to 356\,ms, reaches 47.9 \pick and 70.4 \place on the belt. A
belt-velocity estimate, the median RAFT flow over the moving pixels of the scene camera appended to the
state as two numbers beside a single raw frame, collapses to 24.2 and 26.0. Sixteen CoTracker3~\cite{karaev2024cotracker3} point tracks of the belt zone
appended to the state beside the two raw frames, served at 477\,ms, reach 13.9 \pick and 22.6 \place. Drawing those tracks onto the frame instead (TraceVLA-style~\cite{zheng2024tracevla}, 536\,ms) falls to 5.6 and 8.4.

\section{What Latency Costs: Chunk Supply, Delay and Update Period}
\label{app:latcost}

\begin{table}
  \centering
  \caption{Belt SR (\%, six-suite mean, 60 episodes per task, single run) of the recipe variants against the charged delay $k$, and the share of control steps (\%) on which the client held the chunk's last action at $k{=}6$ and $8$; the gray row is the share the protocol predicts, $\max(0, 2k{-}H)/k$ for $H{=}10$. Ten-action chunks except the $H{=}25$ variant.}
  \label{tab:latcost_arms}
  \small
  \setlength{\tabcolsep}{4pt}
  \begin{adjustbox}{max width=0.94\columnwidth}
  \begin{tabular}{l rrrrr rr}
    \toprule
    & \multicolumn{5}{c}{SR} & \multicolumn{2}{c}{hold-last} \\
    \cmidrule(lr){2-6} \cmidrule(lr){7-8}
    Variant & $k{=}1$ & $k{=}2$ & $k{=}4$ & $k{=}6$ & $k{=}8$ & $k{=}6$ & $k{=}8$ \\
    \midrule
    one frame & 48.8 & 49.3 & 40.6 & 32.7 & 12.9 & 32.7 & 73.7 \\
    two frames & 92.3 & 92.2 & 89.6 & 80.4 & 24.0 & 32.1 & 73.6 \\
    \pid ($H{=}10$) & 96.0 & 96.0 & 92.8 & 86.7 & 31.9 & 31.9 & 73.4 \\
    \pid ($H{=}25$) & 96.5 & 96.1 & 91.7 & 85.2 & 77.5 & 0.0 & 0.0 \\
    \midrule
    \textcolor{black!55}{predicted, $H{=}10$} & & & & & & \textcolor{black!55}{33.3} & \textcolor{black!55}{75.0} \\
    \bottomrule
  \end{tabular}\end{adjustbox}
\end{table}

\paragraph{Two components.} Table~\ref{tab:latcost_arms} separates two costs of delay. Below the point where a ten-action chunk runs out ($k \le 4$, $2k \le H$), success falls gently with the age of the observation, by 3.2 points for \pid and 2.6 for the two-frame variant from $k{=}2$ to $k{=}4$.
From $k{=}6$ the chunk runs out within every update period, and the client holds its last action on a third of the steps at $k{=}6$ and three quarters at $k{=}8$, as $\max(0, 2k{-}H)/k$ predicts. The hold is what collapses the
ten-action variants at $k{=}8$ (12.9 to 31.9), while the same recipe with 25-action chunks holds nothing and keeps 77.5.

\begin{table}
  \centering
  \caption{Chunk supply at $k{=}8$: the $H{=}25$ checkpoint served whole (Full) and with the client keeping its first ten actions (Cap10). SR \% per belt suite, 60 episodes per task, two noise seeds; the last column is Cap10's hold-last (\%, seed 0 / seed 1; Full holds nothing).}
  \label{tab:latcost_cap10}
  \small
  \setlength{\tabcolsep}{4pt}
  \begin{adjustbox}{max width=0.94\columnwidth}
  \begin{tabular}{ll rr rr c}
    \toprule
    & & \multicolumn{2}{c}{seed 0} & \multicolumn{2}{c}{seed 1} & \\
    \cmidrule(lr){3-4} \cmidrule(lr){5-6}
    Family & Belt (m/s) & Full & Cap10 & Full & Cap10 & hold-last \\
    \midrule
    \pick & 0.05 & 85.8 & 54.4 & 82.5 & 51.9 & 73.1 / 73.2 \\
    \pick & 0.15 & 71.1 & 15.8 & 71.1 & 17.8 & 73.7 / 73.6 \\
    \pick & 0.25 & 45.0 & 5.3 & 44.4 & 1.4 & 73.8 / 73.8 \\
    \addlinespace[2pt]
    \place & 0.05 & 95.6 & 58.1 & 95.8 & 55.8 & 73.0 / 73.0 \\
    \place & 0.15 & 95.0 & 39.2 & 93.1 & 33.3 & 73.4 / 73.4 \\
    \place & 0.25 & 72.8 & 17.5 & 70.6 & 18.1 & 73.7 / 73.7 \\
    \bottomrule
  \end{tabular}\end{adjustbox}
\end{table}

\paragraph{Action supply.} Does the 25-action variant hold up at high delay because it was trained on longer chunks,
or because it leaves more actions in the buffer? To separate the two, the same 25-action checkpoint is served whole and capped: in the capped run the client keeps only the first ten of the 25 predicted actions, so the chunk runs out as a ten-action chunk does while the trained policy is unchanged. Table~\ref{tab:latcost_cap10} gives the per-suite results. Where no chunk runs out ($k{=}4$) the cap changes nothing the comparison
can resolve ($+1.0$ points, CI $[-1.7, +4.2]$). At $k{=}8$ the capped client loses 46.2 points and lands at the ten-action recipe's level. The same-checkpoint comparison thus points to the supply of unconsumed actions as the main source of the high-delay advantage.

\paragraph{How much a hold costs.} When a chunk runs out, the client repeats its last action for $2k{-}H$ of every $k$ steps while the belt moves on. We pair each held run with a run at the same delay that holds nothing (Cap10 against Full at $k{=}8$, and the ten-action against the 25-action \pid at $k{=}6$ and $8$) and take the ratio of their success rates. A two-step hold ($k{=}6$) costs nothing these pairs can see (0.97 to 1.08), even where the object moves 2.0\,cm during it. A six-step hold ($k{=}8$) keeps only 0.58 to 0.63 at 1.2\,cm of travel and 0.03 to 0.26 at 6.0\,cm. The cost thus depends on the length of the hold and not only on how far the belt travels.

\begin{table}
  \centering
  \caption{Charged delay $d$ and request period $p$ set separately for \pid (60 episodes per task, single run): SR \% per suite and the four-suite mean, with the mean age of the executed actions, $d + (p{-}1)/2$ control steps.}
  \label{tab:latcost_dxp}
  \small
  \setlength{\tabcolsep}{4pt}
  \begin{adjustbox}{max width=0.94\columnwidth}
  \begin{tabular}{cc c rr rr r}
    \toprule
    & & & \multicolumn{2}{c}{\pick} & \multicolumn{2}{c}{\place} & \\
    \cmidrule(lr){4-5} \cmidrule(lr){6-7}
    $d$ & $p$ & mean age & 0.05 & 0.25 & 0.05 & 0.25 & mean \\
    \midrule
    2 & 2 & 2.5 & 98.3 & 94.2 & 97.5 & 90.0 & 95.0 \\
    2 & 6 & 4.5 & 96.9 & 88.6 & 97.5 & 88.3 & 92.8 \\
    4 & 2 & 4.5 & 97.8 & 90.3 & 97.5 & 88.3 & 93.5 \\
    4 & 6 & 6.5 & 95.6 & 80.6 & 98.6 & 81.7 & 89.1 \\
    \bottomrule
  \end{tabular}\end{adjustbox}
\end{table}

\paragraph{Delay against update period.} Under the protocol a charged delay of $k$ steps fixes two things at once: the first action executed from a new chunk is planned from an observation $k$ steps old (delay $d$), the later ones from older observations as the period goes on, and a new chunk arrives every $k$ steps (update period $p$). Table~\ref{tab:latcost_dxp} sets the two separately for \pid; both are virtual (the server is not run at that throughput), and with $d{+}p \le 10$ no chunk runs out. The client executes actions $d$ to $d{+}p{-}1$ (zero-based) of each chunk, whose mean age is $d + (p{-}1)/2$ steps. Lengthening either costs a few points (the period 2.2 at $d{=}2$ and 4.4 at $d{=}4$, the delay 1.5 at $p{=}2$ and 3.8 at $p{=}6$), and every interval excludes zero. The two settings with the same mean age of 4.5 steps differ by only 0.6 points (CI $[-0.8, +2.1]$), while the corner at 6.5 steps loses 5.9 against 2.5. Within these settings without run-out, the two conditions of equal mean age reach similar success, consistent with the mean age being a useful summary of delay and update period. The intervals resample tasks over one run per setting and do not cover run-to-run evaluator noise.

\section{Additional Explorations}
\label{app:timewin}

\paragraph{Auxiliary point-track heads.}
\label{app:nothelp}
Auxiliary heads supervised by simulator-ground-truth point tracks at training time, the
two lower rows of Tab.~\ref{tab:recipe}a, are inspired by Pri4R~\cite{kim2026pri4r}. Each is a small cross-attention head that fuses the policy's prefix tokens with the current 3D positions of 512 scene points, sampled per training example with a bias toward moving pixels. It predicts their 3D displacement over the next ten control steps under an L1 loss against the simulator's tracks. The head trains with the policy and is dropped at inference, so the served graph is unchanged. In our variant it reads only the $\Delta I_{16}$ slot and the prompt. Against the 16-step window it is trained on, the head moves the columns in both directions. It raises held-out \place (59.7 to 63.5), seq \place (78.5 to 81.1), unseen-depth \pick (53.6 to 58.9, the highest in Tab.~\ref{tab:recipe}a) and both pause columns (45.0 to 50.0 and 36.2 to 38.8). It lowers held-out \pick (91.8 to 88.8) and unseen-depth \place (54.4 to 48.0). With the head, all three windows together give the highest seq \pick in the table (75.9) and 85.4 and 64.4 on the held-out columns. The three-window row lands one delay bin later ($k{=}3$ at 80.3\,ms), so its comparison mixes the input change with the latency it adds (the three windows were not tested without the head).

\section{Failure Analysis}
\label{app:metrics}
\label{app:failures}

\begin{figure*}[t]
  \centering
  \includegraphics[width=\textwidth]{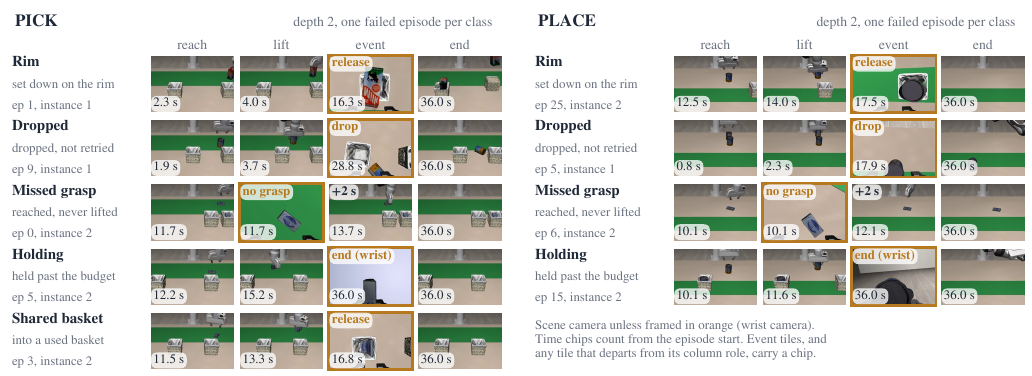}
  \caption{One failed episode per class of Tab.~\ref{tab:forensics} (depth-2 runs), cut at the recorded steps (first
  reach, first lift, the drop or the end of the lift, the last frame; 2\,s after the reach for a missed grasp; the release
  frame for the rim rows). Scene camera unless framed in orange (wrist camera). Rows: \pick rim, dropped, missed grasp (rode past after a reach),
  holding, shared basket; \place rim, dropped, missed grasp, holding.}
  \label{fig:failures}
\end{figure*}

\paragraph{Per-instance record.} Tables~\ref{tab:forensics} and~\ref{tab:latcost_seq} build on a per-instance record that assigns each instance a stage by geometric
latches on simulator state, the same for every model. \emph{Reached} latches when the end-effector comes within 12\,cm of
the instance at any control step, \emph{lifted} when the instance rises more than 3\,cm above its rest height, and \emph{placed}
when the dwell-and-matching latch that scores the task credits the instance. Each instance takes its deepest latched stage
(placed implies lifted, and lifted implies reached). On \pick, the
scene itself can move an instance toward a stationary gripper, so proximity alone could turn a never-pursued instance into
reached. Over the \pick seq runs of the five native-input models that attempt these suites (all but VLANeXt; depths 1--3, one
noise seed), instances reached but never lifted sit at a median of 5.0\,cm, inside grasp range, and only 3.9\% lie in the grazing
band between 10 and 12\,cm. 

\paragraph{Where the repetition loss lands.} Table~\ref{tab:forensics} re-evaluates \pid on the seq suite with the
per-instance record above and the lift and drop events, final basket and basket sharing of every instance.
For every failed episode it classes the first instance that was not placed. Two classes carry most of the loss. The first is
a failed placement: the object is set down on the basket rim or wall (it ends above its rest height with the gripper away), or
is dropped beside the path and never retried. Together these are 46\% of the \pick failures and 73\% of the \place failures over
the three depths. The second is an instance that was never lifted before it rode out of reach, about four of ten \pick
failures at every depth (40, 40 and 38\%) and 17\% of \place. In most of these, the gripper had come within reach of it (40, 35
and 30\% of the \pick failures at depths 1--3), mostly on the first instance. Holding an object past the budget (9\% and 11\%)
and putting a second object into an already used basket (6\% of \pick, none on \place) are smaller shares of the observed failures. Figure~\ref{fig:failures} shows, for each class, the first failed episode in task and index order whose first unplaced instance has that class. These
runs share the episode seeds of the reference runs. Their success rates lie within 0.6 points of the nearest reference seed at five of the six depths and 5.8 points below it at \pick depth 3 (58.3 against 65.8 and 64.2). The two-seed reference means are 86.9 / 71.9 / 65.0 on \pick and 90.3 / 83.6 / 83.8 on \place at depths 1--3.

\begin{table}
  \centering
  \caption{Per-instance failure analysis of $\pi_{\Delta}$ (one run per family and depth): the class of the first unplaced instance of each failed episode. Rim = set down on the basket rim or wall; dropped = back down outside every basket, no retry; rode past = never lifted; holding = still in the gripper at the budget end; shared = put into a basket already credited to another instance. SR is the run's own; the reference values are in the text.}
  \label{tab:forensics}
  \small
  \setlength{\tabcolsep}{3pt}
  \begin{adjustbox}{max width=0.94\columnwidth}
  \begin{tabular}{llrr rrrrrr}
    \toprule
    Family & Depth & Eps. & SR & Fails & Rim & Dropped & Rode past & Holding & Shared \\
    \midrule
    \pick & 1 & 360 & 86.7 & 48 & 14 & 10 & 19 & 5 & 0 \\
    \pick & 2 & 180 & 73.3 & 48 & 9 & 13 & 19 & 5 & 2 \\
    \pick & 3 & 120 & 58.3 & 50 & 13 & 8 & 19 & 3 & 7 \\
    \midrule
    \place & 1 & 360 & 90.3 & 35 & 16 & 9 & 4 & 6 & 0 \\
    \place & 2 & 180 & 82.8 & 31 & 14 & 8 & 7 & 2 & 0 \\
    \place & 3 & 120 & 85.0 & 18 & 5 & 9 & 3 & 1 & 0 \\
    \bottomrule
  \end{tabular}\end{adjustbox}
\end{table}

\begin{table*}
  \centering
  \caption{Later instances on the seq suites (fixed layouts; 30 episodes per task at $N{=}2$ and 20 at $N{=}3$). Placed: share of episodes whose instance $i$ is placed. Conditional: instance $i$ placed given instance $i{-}1$ placed and $i$ engaged (reached on \pick, lifted on \place), CI over episodes. Never reached: later instances the gripper never came within 12\,cm of, and how many of them follow an unplaced instance. Shared: later instances put into a basket another instance already holds. \pid at 69.9\,ms ($k{=}2$), $\pi_{0.5}$ at 92\,ms ($k{=}3$).}
  \label{tab:latcost_seq}
  \small
  \setlength{\tabcolsep}{4pt}
  \begin{adjustbox}{max width=0.94\textwidth}
  \begin{tabular}{llc rrr ll rr r}
    \toprule
    & & & \multicolumn{3}{c}{placed (\%)} & \multicolumn{2}{c}{conditional (\%)} & \multicolumn{2}{c}{never reached} & \\
    \cmidrule(lr){4-6} \cmidrule(lr){7-8} \cmidrule(lr){9-10}
    Model & Family & $N$ & $i{=}1$ & $i{=}2$ & $i{=}3$ & $i{=}2$ & $i{=}3$ & $n$ & after failure & shared \\
    \midrule
    \pid & \pick & 2 & 85.6 & 76.7 & -- & 86.8 [81.6, 92.1] & -- & 13 & 11 & 2 \\
     & \pick & 3 & 83.3 & 79.2 & 65.8 & 89.8 [83.7, 95.9] & 79.6 [71.0, 87.1] & 23 & 19 & 6 \\
     & \place & 2 & 91.1 & 88.3 & -- & 93.1 [88.8, 96.9] & -- & 1 & 1 & 0 \\
     & \place & 3 & 96.7 & 92.5 & 90.0 & 93.9 [89.5, 97.4] & 94.5 [90.0, 98.2] & 4 & 4 & 0 \\
    \midrule
    $\pi_{0.5}$ & \pick & 2 & 70.6 & 40.0 & -- & 50.0 [41.1, 58.9] & -- & 22 & 19 & 0 \\
     & \pick & 3 & 61.7 & 45.0 & 29.2 & 62.0 [50.7, 73.2] & 53.1 [38.8, 67.3] & 56 & 48 & 2 \\
     & \place & 2 & 57.2 & 77.8 & -- & 84.5 [76.7, 91.3] & -- & 2 & 2 & 0 \\
     & \place & 3 & 66.7 & 77.5 & 68.3 & 86.1 [78.5, 93.7] & 84.6 [76.9, 91.2] & 11 & 10 & 0 \\
    \bottomrule
  \end{tabular}\end{adjustbox}
\end{table*}

\paragraph{Later instances.} Table~\ref{tab:latcost_seq} reads the seq runs instance by instance with the
same per-instance record, for \pid at its deployment delay and for the one-frame $\pi_{0.5}$ of
Tab.~\ref{tab:main}. On \pid, a later instance that is engaged after the previous one was placed succeeds about as often as the first instance does overall (conditional columns against $i{=}1$). This conditional reading leaves out episodes with an earlier failure, so it does not isolate the effect of repetition itself. Earlier failures do compound. Most later instances the gripper never approached follow an instance that was not placed (11 of 13 at $N{=}2$ and 19 of 23 at $N{=}3$ on \pick). The one-frame $\pi_{0.5}$ differs on \pick. At
$N{=}2$ a reached second instance is placed less often than the first (50.0\% against 70.6, the same conditional reading). Its remaining failures are
mostly a reach without a grasp, and most of its never-reached instances follow an earlier failure. On \place its later
instances are placed more often than the first.

\section{Real-Robot Study}
\label{app:realrobot}

\begin{figure*}[t]
  \centering
  \includegraphics[width=\textwidth]{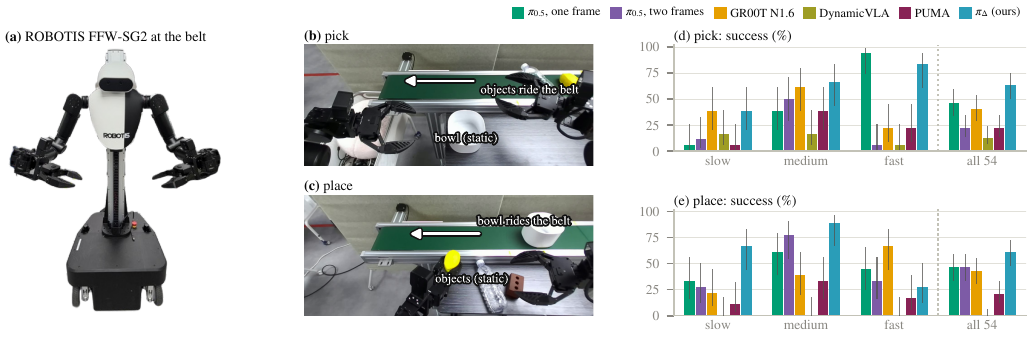}
  \caption{Real-robot study. (a) The ROBOTIS FFW-SG2. (b, c) Head-camera views of the \pick and the \place scene.
  (d, e) Success per belt speed and over all 54 trials, per policy and task; whiskers are 95\% Wilson intervals (18 trials per
  speed, 54 overall).}
  \label{fig:realrobot}
\end{figure*}

\begin{table}
  \centering
  \caption{Real-robot successes per belt speed (18 trials, 6 per object) and over all 54 trials per task, and the mean subgoal progress (fraction of the three graded subgoals passed, over the 54 trials).}
  \label{tab:realrobot}
  \small
  \setlength{\tabcolsep}{2.6pt}
  \begin{adjustbox}{max width=0.94\columnwidth}
  \begin{tabular}{l rrrr rrrr rr}
    \toprule
    & \multicolumn{4}{c}{\pick} & \multicolumn{4}{c}{\place} & \multicolumn{2}{c}{progress} \\
    \cmidrule(lr){2-5} \cmidrule(lr){6-9} \cmidrule(lr){10-11}
    Policy & slow & med. & fast & all & slow & med. & fast & all & \pick & \place \\
    \midrule
    $\pi_{0.5}$, one frame & 1 & 7 & 17 & 25 & 6 & 11 & 8 & 25 & 0.61 & 0.73 \\
    $\pi_{0.5}$, two frames & 2 & 9 & 1 & 12 & 5 & 14 & 6 & 25 & 0.36 & 0.81 \\
    GR00T N1.6 & 7 & 11 & 4 & 22 & 4 & 7 & 12 & 23 & 0.52 & 0.60 \\
    DynamicVLA & 3 & 3 & 1 & 7 & 0 & 0 & 0 & 0 & 0.20 & 0.00 \\
    PUMA & 1 & 7 & 4 & 12 & 2 & 6 & 3 & 11 & 0.42 & 0.39 \\
    \pid & 7 & 12 & 15 & 34 & 12 & 16 & 5 & 33 & 0.69 & 0.83 \\
    \bottomrule
  \end{tabular}\end{adjustbox}
\end{table}

\paragraph{Setup.} The robot is a ROBOTIS FFW-SG2~\cite{robotis2025aiworker}, a bimanual mobile manipulator with a head
camera and one wrist camera per arm, standing at a conveyor belt that runs at three speeds (slow, medium, fast). Three objects
are used, a lemon, a plastic bottle and a brick. In the \pick task the three objects ride the belt and the instruction names
one of them (``Grabbing a lemon on the conveyor belt''); the trial succeeds when that object rests in a static bowl. In the
\place task the objects sit still on the table and the bowl rides the belt (``Grab the lemon and place it into the basket on
the conveyor belt''). A human grader scores three subgoals per trial (\pick: touch, pick, place; \place: pick up, carry, place);
success requires all three and progress is the fraction passed. The 324 demonstrations are 54 per task and object, recorded at 15\,Hz with the three cameras, with 36 further episodes held out for validation. The client also runs at 15\,Hz. The
one-frame $\pi_{0.5}$ is a full finetune of the public base weights on the released $\pi_{0.5}$ ALOHA configuration (50-action
chunks), served at ten flow steps. A two-frame $\pi_{0.5}$, added here as a control beyond the five policies of Sec.~\ref{sec:realrobot}, is finetuned in full on the same configuration and also receives the head-camera frame from 133\,ms earlier; it is served like the one-frame policy. The \pid policy keeps the input, finetuning and sampling choices of Sec.~\ref{sec:recipe} on
that same configuration: $\Delta I_2$ and $\Delta I_5$ at the 15\,Hz camera (133 and 333\,ms), rank-64 adapters on the
language model, and two flow steps. GR00T N1.6 takes one frame, with its embodiment projector initialized from the BEHAVIOR
R1 Pro projector slot of the released checkpoint, and samples four flow steps. PUMA is finetuned in full from the
Qwen3-VL-4B-Instruct-Action weights its released recipe starts from and regresses actions directly. DynamicVLA is
warm-started from the released DOM checkpoint with its two-frame window ($t{-}2$, $t$) and ten flow steps. Every policy is
served at its saved checkpoint with the lowest validation loss. Trials are six per object at each speed.

\paragraph{Results.} Table~\ref{tab:realrobot} and Figure~\ref{fig:realrobot} give the per-speed counts behind Sec.~\ref{sec:realrobot}. \pid leads on both tasks, 34 of 54
on \pick and 33 on \place, and on mean progress (0.69 and 0.83); the one-frame $\pi_{0.5}$ follows with 25 and 25, GR00T N1.6
with 22 and 23, the two-frame $\pi_{0.5}$ with 12 and 25, PUMA with 12 and 11, and DynamicVLA with 7 and 0. Without the two-frame $\pi_{0.5}$, the order is the same on both tasks and on progress. The speed profiles differ. The one-frame $\pi_{0.5}$
varies most with speed (1, 7 and 17 of 18 from the slow to the fast \pick belt; 6, 11 and 8 on \place). The two-frame $\pi_{0.5}$ peaks at the medium belt on both tasks (2, 9 and 1 on \pick; 5, 14 and 6 on \place). The lowest
per-speed count of \pid is 5 of 18 (fast \place), against 1 of 18 for both $\pi_{0.5}$ baselines and PUMA, and 4 for GR00T N1.6.

\paragraph{The two purpose-built models.} On \place, DynamicVLA never lifted an object. Its recorded end-effector trajectories differ from those of the other policies in two ways. It moves mainly its left arm (the arm with the larger end-effector displacement) on 50 of its 54 \place trials, while the one-frame $\pi_{0.5}$ and \pid do so on 18 each. It also starts
late: its median departure, the time until an arm's measured end-effector has moved 5\,cm from its start pose, is 8.7 to
13.7\,s per speed against 1.4 to 2.4\,s for the one-frame $\pi_{0.5}$ and \pid (medians over the trials that move 5\,cm: 17, 17 and 14 of 18 for DynamicVLA, all 18 for the other two). On the fast \place belt PUMA takes a median 6.6\,s to move an end effector 5\,cm, against 0.7 and 1.1\,s on the slower belts, and 2 of its 18 fast-belt trials never moved 5\,cm (its median is over the other 16). These failures may come from the gap between the demonstrations and the evaluation conditions or from
the models themselves.

\paragraph{Two-frame control.} The two-frame policy sees the past head-camera frame from which the 133\,ms difference
image of \pid is computed, and it learns from the same demonstrations. It still has fewer successes than the one-frame policy on
\pick and the same number on \place, while \pid has the most on both tasks. On the fast \pick belt the two-frame policy succeeds once where the one-frame policy succeeds 17 times, and 14 of its 18 trials there pass no subgoal. In simulation, by contrast, the
two-frame $\pi_{0.5}$ scores above the one-frame model in every column of Tab.~\ref{tab:main}. A past frame alone therefore does not
account for the gain of \pid on the robot.

\paragraph{Possible reasons the second frame does not carry over.} The two settings differ in their training data, in amount and in how it was produced, which may explain the difference. The simulated two-frame model learns from 4{,}320 demonstrations (1{,}005{,}792 control steps at 25\,Hz) over 40k steps, the robot policy from 324 (80{,}614 frames at 15\,Hz), served at step 2{,}000 of its run. The simulated demonstrations come from a scripted controller whose commands contain a term proportional to
the belt velocity, so the motion between two frames predicts the action directly. The robot demonstrations are teleoperated. In teleoperation, the action follows the operator's reaction to the scene rather than a fixed function of the belt velocity, so the motion between two frames may predict it less directly.

\ifdefined\NOVIDEOS\else\input{sections/app_videos}\fi

\fi
\ifdefined\SUPPONLY
{\small
\bibliographystyle{ieeenat_fullname}
\bibliography{refs}
}
\fi

\end{document}